\pdfoutput=1

\documentclass[10pt,twocolumn,letterpaper]{article}

\usepackage[pagenumbers]{cvpr} %

\usepackage[most]{tcolorbox}
\usepackage{booktabs}
\usepackage{tabularx}
\usepackage{graphicx,multirow}
\usepackage[table]{xcolor}

\usepackage{booktabs}
\usepackage{tabularx}
\usepackage{listings}
\usepackage{amsmath,amssymb} %
\usepackage[table]{xcolor}

\lstdefinestyle{tfbase}{basicstyle=\ttfamily\scriptsize, columns=flexible, keepspaces=true,
  showstringspaces=false, aboveskip=2pt, belowskip=2pt, xleftmargin=0pt}
\lstdefinestyle{tfplain}{style=tfbase}
\lstdefinestyle{tfturtle}{style=tfbase, breaklines=true, breakindent=2em,
  morecomment=[l]{\#}, morestring=[b]", commentstyle=\color{gray}\itshape, stringstyle=\color{teal!70!black}}
\lstdefinestyle{tfsparql}{style=tfbase, breaklines=true,
  morekeywords={SELECT,WHERE,FILTER,ORDER,BY,GROUP,AS,GROUP_CONCAT,STR},
  keywordstyle=\bfseries, sensitive=true}
\newcolumntype{Y}{>{\raggedright\arraybackslash}X}
\definecolor{cvprblue}{rgb}{0.21,0.49,0.74}
\usepackage[pagebackref,breaklinks,colorlinks,allcolors=cvprblue]{hyperref}

\definecolor{plancolor}{RGB}{30,60,140}

\newcommand{\supp}{\textit{Supplementary Material}}
\providecolor{blindbg}{HTML}{E7DDF7}
\providecolor{ftbg}{HTML}{CEC0ED}
\providecolor{grouphead}{HTML}{F3F0FA}

\newcommand{\sd}[2]{#1\,{\fontsize{6.5}{8}\selectfont(#2)}}
\newcommand{\nq}[1]{{\color{gray}\itshape #1}}

\newcommand{\schema}[1]{\texttt{#1}}

\usepackage{colortbl} %

\makeatletter
\newcommand{\citeS}[2][]{{\@fileswfalse\ifx\relax#1\relax\cite{#2}\else\cite[#1]{#2}\fi}}
\makeatother

\definecolor{cvprblue}{rgb}{0.21,0.49,0.74}
\usepackage[pagebackref,breaklinks,colorlinks,allcolors=cvprblue]{hyperref}
\usepackage{listings}

\def\confName{CVPR}
\def\confYear{2027}

\title{ToothFairy-VQA: Ontology-Driven Visual Question \\ Answering on 3D Maxillofacial CBCT}

\author{Kevin Marchesini$^{*}$ \quad Nicola Morelli$^{*}$ \quad Costantino Grana \quad Federico Bolelli$^{\dagger}$\\
University of Modena and Reggio Emilia, Italy\\
{\small $^{*}$Equal contribution \quad $^{\dagger}$Corresponding author}
}

\begin{document}
\maketitle

\begin{abstract}

Medical vision-language models (Med-VLMs) have made substantial progress in visual question answering (VQA) on 2D images, yet extending these capabilities to 3D medical imaging remains challenging due to the scarcity and high cost of annotated volumetric data. In dentistry, existing CBCT vision-language research has primarily focused on radiology report generation, with poor results, while VQA, offering a more targeted and easier-to-evaluate approach, remains unexplored. To address this gap, we introduce \textbf{ToothFairy-VQA}, a dataset including 140,147 question-answer pairs from 622 maxillofacial CBCT scans, coming from ToothFairy4. In order to build the dataset, we define an ontology that unifies segmentation masks and radiology reports into patient knowledge graphs. These graphs enable clinicians to resolve inconsistencies between the two annotation sources and are then queried to generate reliable question-answer pairs. 

Given the challenges of evaluating heterogeneous VQA answers, we also introduce \textbf{ToothFairy-Bench}, which defines task-specific metrics for structured answers and a clinician-calibrated metric for free-text descriptions.
Using this benchmark, we evaluate four open-weight 3D medical VLMs in zero-shot and fine-tuned settings, with blind controls assessing reliance on linguistic priors. Fine-tuning on ToothFairy-VQA substantially improves performance, demonstrating the dataset's utility for adapting existing models to dental CBCT. 
The code is publicly released at {\footnotesize \url{https://github.com/AImageLab-zip/ToothFairyVQA-Ontology}}, and the dataset at {\footnotesize \url{https://ditto.ing.unimore.it/toothfairyvqa/}}.

\vspace{-4pt}
\end{abstract}

\begin{figure}[t]
    \centering
    \includegraphics[width=\columnwidth]{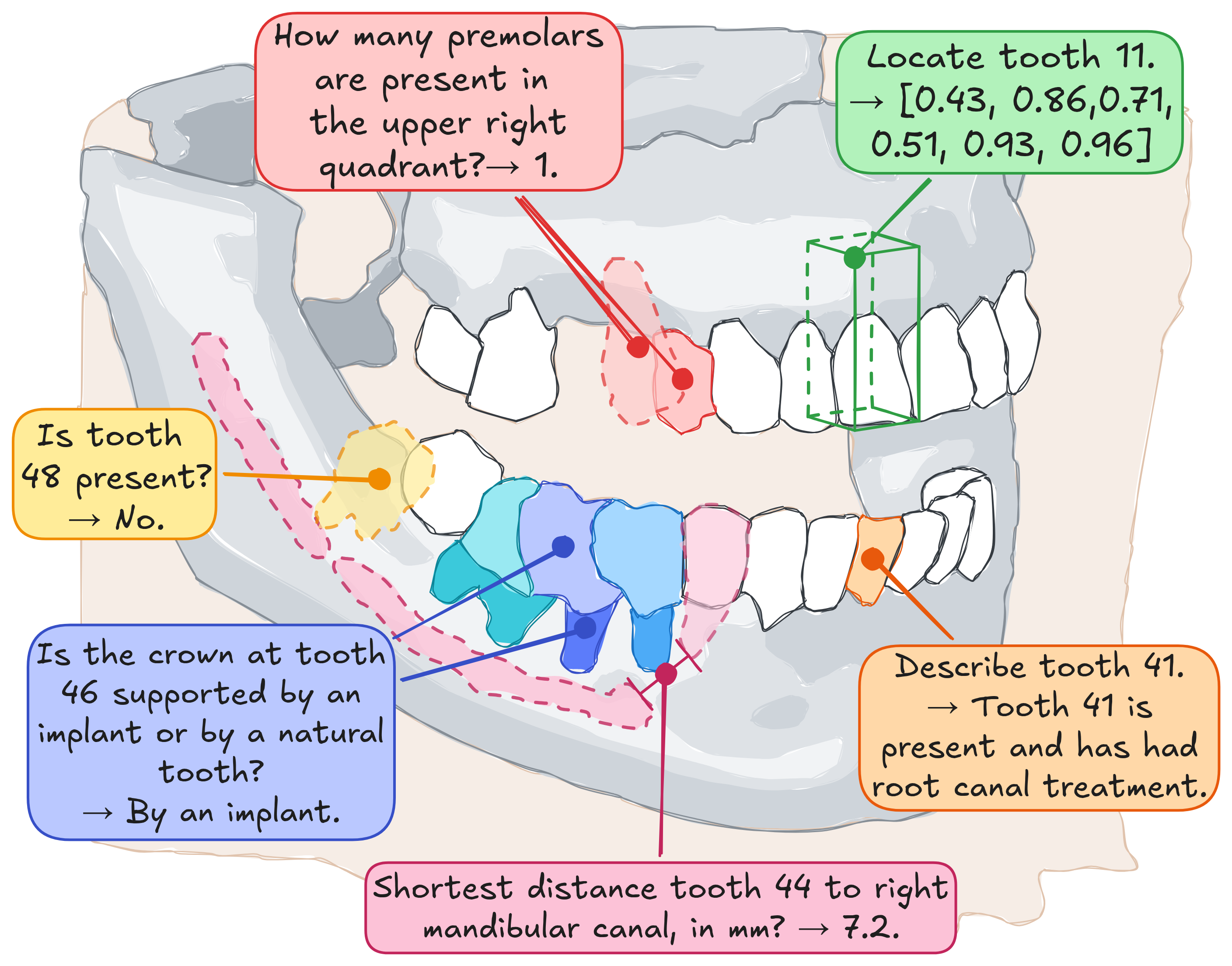}
    \caption{\textbf{Examples from ToothFairy-VQA.}
    Question-answer pairs illustrating anatomical identification, counting, 3D localization, spatial measurements, and clinical findings on a CBCT scan.}
    \label{fig:vqa_ex}
    \vspace{-4pt}
\end{figure}

\section{Introduction}

Vision-language models (VLMs) have become general-purpose visual reasoners. Instruction tuning over large image-text corpora~\cite{Liu2023llava1, Liu2024llava15}  has enabled models to describe scenes, follow complex visual instructions, and answer questions about image content. Visual question answering (VQA)~\cite{Antol2015VQA, Hudson2019GQA} has become both a natural interface for interacting with these models and a standard means of evaluating their perceptual and reasoning capabilities.

Clinical routine is, in principle, a natural setting for this interface~\cite{Lau2018}, as interpreting radiological examinations involves answering targeted questions, such as whether an anatomical structure is present, where a lesion is located, how extensive it is, or how close it lies to critical structures.
In recent years, medical VQA has followed this direction mostly in 2D: datasets covering radiographs, CT and MRI slices, and pathology images~\cite{Lau2018,Liu2021,He2020,Zhang2023} have supported the development of 2D medical VLMs~\cite{Li2023llava-med,Moor2023,Sellergren2025}, while progress on volumetric imaging has been more limited. 
The few existing 3D medical VLMs~\cite{Wu2025radfm,Bai2024m3d,Xin2025med3dvlm,Hamamci2026ctchat} mostly target chest and abdominal CT~\cite{Bai2024m3d,Chen2025}.
The main bottleneck is data rather than architecture: annotating 3D volumes and writing clinical reports are costly, while 2D question-generation methods do not readily extend to volumes without structured representations.

Dentistry and maxillofacial surgery make this gap concrete. The modalities providing the richest diagnostic information in this field are 3D: cone-beam computed tomography (CBCT), the standard for implant planning, impacted-tooth assessment and surgical risk evaluation~\cite{Benavides2026}, and intraoral scans (IOS), which capture dental surface geometry for restorative and orthodontic applications. 
However, dental VLM research has largely focused on 2D panoramic radiographs~\cite{DentVFM,Hao2025mmoral,Jha2026dentiask,PanDent2026} and intraoral photographs~\cite{DentVFM,DentVLM2026,Zelelew2026iop}, and in particular no VQA benchmark exists for maxillofacial CBCT volumes, leaving VLMs' ability to understand and reason over this clinically rich modality largely unexplored. 
Existing vision-language work on dental CBCT has instead focused on radiology report generation, producing free-text descriptions of entire examinations~\cite{ToothFairy4}.  Nevertheless, generating clinically accurate reports from 3D volumes remains challenging, as studies show that models frequently omit relevant findings~\cite{ToothFairy4,Bites2Text,CTPA2025}. This motivates us to explore VQA in the maxillofacial domain, which offers a more tractable task for VLMs by focusing on targeted questions with well-defined, easier-to-evaluate answers.

Creating a VQA dataset from scratch requires extensive and time-consuming expert annotation. Taking inspiration from previous scene-graph-based approaches~\cite{Johnson2017clever,Hudson2019GQA,Yan2023CLEVR3D,Bae2023}, we instead derive questions and answers from existing annotations. In maxillofacial imaging, ToothFairy4 provides a rich source of 3D segmentation masks~\cite{ToothFairy2a,ToothFairy2b,ToothFairy} and radiological reports~\cite{ToothFairy4}, which contain complementary information. 
To unify these sources, we define a clinician-validated ontology using the Web Ontology Language (OWL)~\cite{OWL} and construct patient knowledge graphs in the Resource Description Framework (RDF)~\cite{RDF}, integrating anatomical structures and clinical findings into a shared, extensible representation. These graphs support the identification and resolution of annotation inconsistencies and the systematic generation of questions and verifiable answers through structured queries over the graphs.

On this basis we introduce ToothFairy-VQA, the first VQA dataset for 3D maxillofacial CBCT, comprising 140{,}147 question-answer pairs across 622 scans from ToothFairy4~\cite{ToothFairy4}.
From the patient graphs, we generate questions and verifiable answers across 16 families, covering anatomical recognition, counting, spatial relationships, 3D localization, measurements, and clinical findings, with both structured and open-ended free-text answers (\cref{fig:vqa_ex}).

We complement the dataset with ToothFairy-Bench, an evaluation protocol combining answer-type-specific metrics with a tailored version of the LLM-based GREEN metric~\cite{GREEN} and optimized against expert-reviewed answers for free-text evaluation.
The benchmark also includes test questions with unseen phrasings to assess generalization beyond memorized templates. 
With this benchmark, we evaluate four 3D VLMs~\cite{Xin2025med3dvlm,Wu2025radfm,Bai2024m3d,Hamamci2026ctchat} in zero-shot and fine-tuned settings, showing substantial gains from fine-tuning, while blind controls suggest that models still rely partly on language patterns rather than visual information.

In summary, our contribution is fivefold: (i) ToothFairy-VQA, the first VQA dataset for 3D maxillofacial CBCT, comprising 140{,}147 question-answer pairs across 622 scans; (ii) a clinician-defined ontology for the construction of patient knowledge graphs from different annotation sources; (iii) an ontology-driven pipeline for generating diverse questions and verifiable answers from these graphs; (iv) ToothFairy-Bench, an evaluation protocol with answer-type-specific metrics; and (v) an empirical study of 3D VLMs in zero-shot and fine-tuned settings. 
\begin{figure*}[t]
    \centering
    \includegraphics[width=\textwidth]{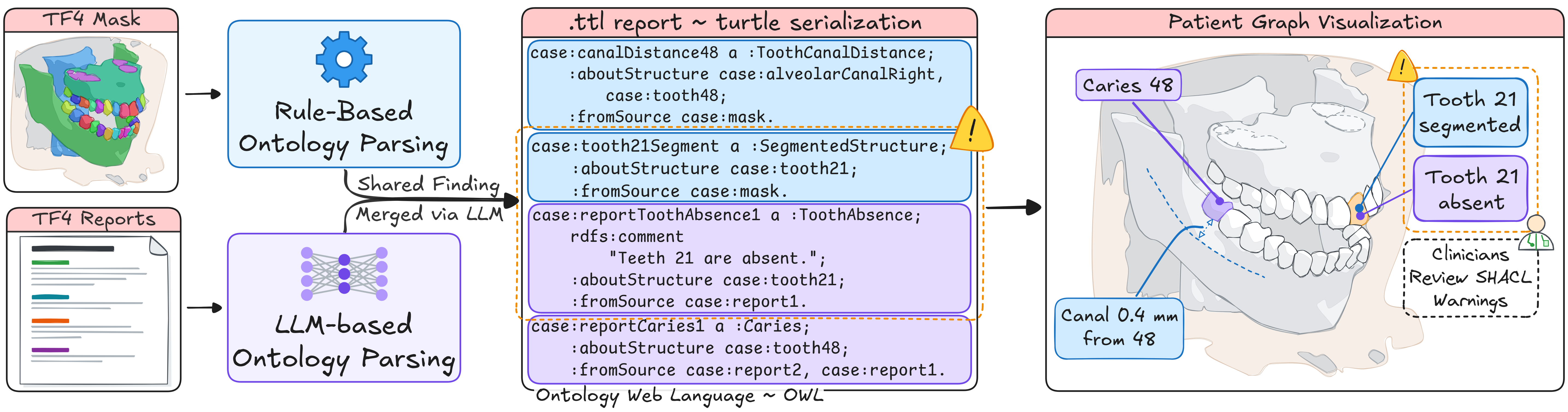}
    \caption{\textbf{Overview of the patient graph generation and validation pipeline.} Segmentation masks and radiological reports are processed through rule-based and LLM-based ontology parsing. The extracted information is merged into the final patient graph, illustrated through an example of its Turtle representation. Potential inconsistencies are identified and resolved by clinicians via a patient graph visualization.}
    \label{fig:patient_graph_pipeline}
\end{figure*}

\section{Related Work}

\noindent\textbf{Medical vision-language models.} Contrastive image-text pretraining, introduced by CLIP~\cite{radford2021clip}, and visual instruction tuning, advanced by LLaVA~\cite{Liu2023llava1} and LLaVA-1.5~\cite{Liu2024llava15}, established two foundational approaches for vision-language models. 
Medical VLMs such as LLaVA-Med~\cite{Li2023llava-med}, Med-Flamingo~\cite{Moor2023}, and MedGemma~\cite{Sellergren2025} adopt similar approaches, training on large 2D biomedical datasets.

Extending VLMs to 3D requires volumetric processing and large training datasets, a combination achieved by relatively few works. Existing models~\cite{Wu2025radfm,Bai2024m3d,shi2025Med-2e3,Xin2025med3dvlm,Hamamci2026ctchat} typically combine a 3D visual encoder, a projector aligning visual features with language embeddings, and an LLM for text generation, \eg{}, Llama and Qwen.
RadFM~\cite{Wu2025radfm} and M3D-LaMed~\cite{Bai2024m3d} both use a 3D Vision Transformer (ViT), but differ in feature projection: RadFM uses a Perceiver module, while M3D-LaMed combines spatial pooling with an MLP projector. Med-2E3~\cite{shi2025Med-2e3} extends M3D-LaMed with a 2D encoder and question-guided slice selection for finer details.
Med3DVLM~\cite{Xin2025med3dvlm} instead uses a decomposed 3D convolutional encoder and dual-stream projector for high-resolution volumes, while CT-CHAT~\cite{Hamamci2026ctchat} uses a CLIP-based encoder trained on chest CT for both question answering and report generation. However, these models remain unexplored on dental CBCT.

\smallskip\noindent\textbf{Dental and maxillofacial imaging.}
Dental imaging research has advanced mainly through challenges, \eg{}, ToothFairy evolved from inferior alveolar canal segmentation~\cite{Cipriano2022access,Cipriano2022cvpr,Lumetti2024icpr,Lumetti2024access,ToothFairy} to multi-structure segmentation~\cite{ToothFairy2a,ToothFairy2b,ToothFairy3}, while STS~\cite{wang2026sts} addressed semi-supervised tooth segmentation in panoramic radiographs and CBCT, and ToothSeg~\cite{vanNistelrooij2026toothseg} tooth instance segmentation and numbering in CBCT. Dental VLM research remains largely 2D, with MMOral~\cite{Hao2025mmoral}, DentiAsk~\cite{Jha2026dentiask}, and PanDent~\cite{PanDent2026} focusing on panoramic radiographs, and DentVLM~\cite{DentVLM2026} also incorporating intraoral photographs.
ToothFairy4~\cite{ToothFairy4} was the first dataset introducing radiological reports alongside CBCT segmentation masks, extending supervision to clinical text. 
Other 3D dental studies remain limited: DentVFM~\cite{DentVFM} is pretrained on CBCT without language generation capabilities, but its weights are not public, while IOSVLM~\cite{Xiong2026IOSVLM} supports VQA on 3D intraoral scans, but its dataset is not released.

\smallskip\noindent\textbf{VQA datasets and structured question generation.} Medical VQA datasets have primarily focused on 2D imaging, from clinician-authored questions in VQA-RAD~\cite{Lau2018} and SLAKE~\cite{Liu2021} to automatically generated questions in PMC-VQA~\cite{Zhang2023} and visually grounded questions in GEMeX~\cite{liu2025gemex}.
More recently, 3D VQA datasets have emerged: M3D-Data~\cite{Bai2024m3d} and RadGenome-Chest CT~\cite{zhang2025RadGenome-Chest} generate questions from radiology reports, while DeepTumorVQA~\cite{Chen2025} generates questions from lesion segmentation masks. Paired 3D scans and clinical reports are also becoming available beyond chest CT, \eg{}, for brain MRI~\cite{Marchesini2026reportx}.
Unlike these approaches, our method integrates heterogeneous annotation sources into clinician-defined knowledge graphs, enabling the identification and reconciliation of inconsistencies across sources and the systematic generation of diverse questions through ontology-driven queries.

In general-domain VQA, programmatic question generation has been explored using synthetic scenes~\cite{Johnson2017clever}, real-world scene graphs~\cite{Hudson2019GQA}, 3D point clouds~\cite{Yan2023CLEVR3D}, and knowledge graphs~\cite{Tran2025}.  In the medical domain, the closest approach is EHRXQA~\cite{Bae2023}, which generates questions by combining electronic health records with 2D chest X-rays. To our knowledge, ours is the first graph-based question-generation approach for 3D medical volumes, integrating segmentation masks and radiology reports through a clinician-defined ontology.

\begin{figure*}[t]
    \centering
    \includegraphics[width=\textwidth]{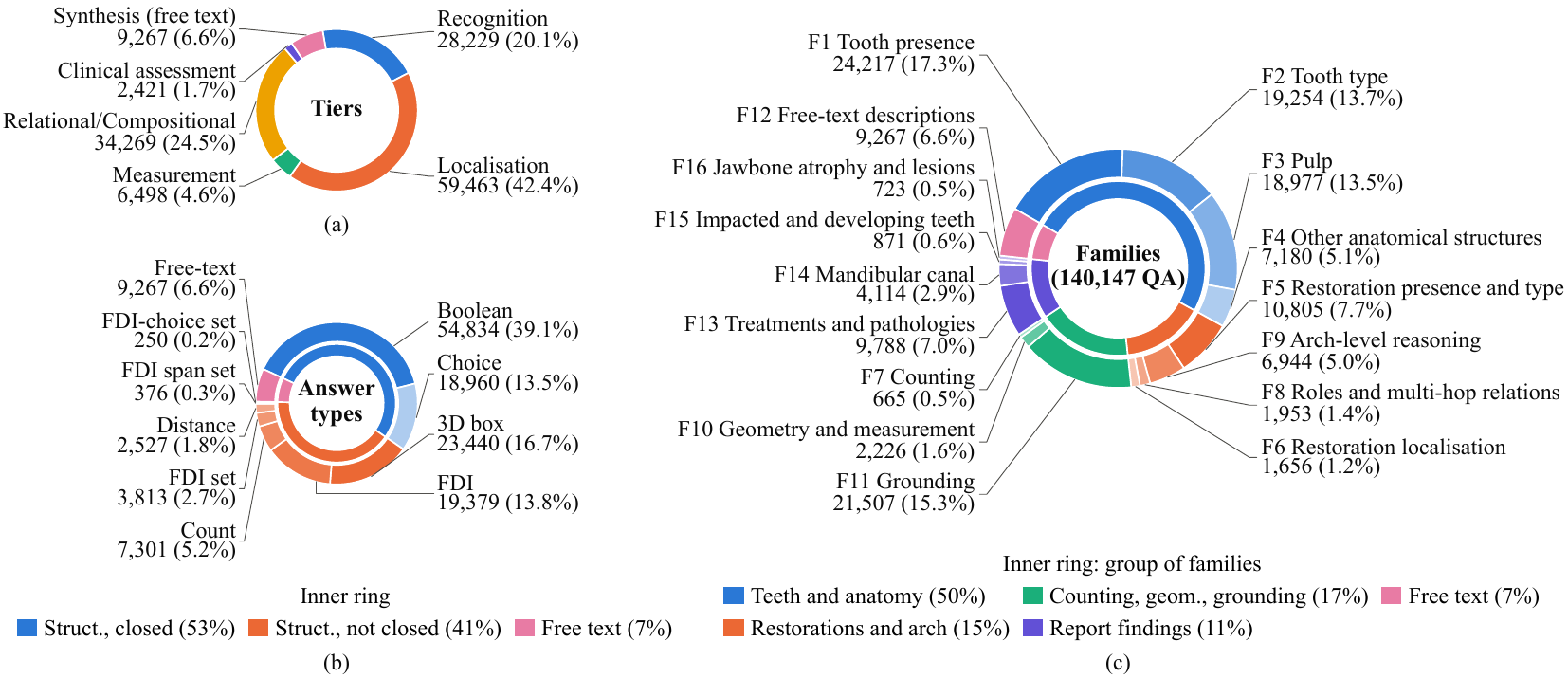}
    
    \caption{\textbf{Distribution of ToothFairy-VQA questions.}
    Distribution across (a) six question tiers,
    (b) answer types, and (c) 16 question families.
    Inner rings group types and families into broader categories.
    Counts and percentages refer to the full dataset.}

    \label{fig:dataset_distribution}
\end{figure*}

\section{From Annotations to Patient Graphs}
\label{sec:patient_graphs}
ToothFairy-VQA builds on ToothFairy4~\cite{ToothFairy4}, comprising 622 CBCT volumes with 1{,}000 radiological reports (one or more per case) and segmentation masks for 527 cases. To leverage both annotation sources for VQA generation and resolve potential conflicts, we first integrate them into a common representation. To this end, we define a clinician-validated ontology that provides a common vocabulary for anatomical structures, findings, and their relationships, while allowing additional annotation sources to be incorporated as they become available. Using this ontology, we construct a patient graph from each CBCT scan and its available annotations, providing a unified foundation for subsequent VQA generation. \supp{} provides 3D visualizations of both the ontology graph and an example patient-specific knowledge graph.

\subsection{Ontology Definition}
\label{sec:ontology}

The ontology is developed through an iterative process involving clinical experts, where we use the Web Ontology Language (OWL)~\cite{OWL} to define it and the Resource Description Framework (RDF)~\cite{RDF} to represent patient-specific knowledge graphs, serialized in Turtle~\cite{Turtle}. 

We systematically analyze both annotation sources: segmentation masks, examining all labels to identify anatomical structures and their properties, and radiological reports, using an LLM to extract and aggregate clinical findings, attributes, and relationships across the entire ToothFairy4 dataset. 
Based on this analysis, we define the ontology's classes and properties, then refine and validate them with clinicians to ensure clinical relevance and consistency.

The resulting ontology comprises 47 classes, 11 object properties, and 33 attribute properties. It covers anatomical structures such as teeth, pulps, jawbones, mandibular canals, maxillary sinuses, and the pharynx, as well as dental restorations and findings such as caries, periapical lesions, and tooth absence. Each finding is linked to the structures it concerns through role-specific relations and to its source, either a segmentation mask or a radiological report. This preserves provenance and enables the assessment of agreement between annotation sources. 

Finally, we define validation rules on the patient graph via Shapes Constraint Language (SHACL)~\cite{w3c_shacl_2017}, used to detect potentially inconsistent annotations. These rules comprise 51 node shapes that constrain the properties and relationships of graph entities to ensure structural consistency and clinical plausibility.

\subsection{Patient Graph Generation and Validation}
\label{subsec:graph}

The ontology serves as the schema for patient-specific knowledge graphs, represented by the aforementioned resources. For each ToothFairy4 case, we construct a patient graph by representing segmentation masks and radiological reports using the ontology's classes, attributes, and relationships. As shown in~\cref{fig:patient_graph_pipeline}, the two sources require different processing strategies: segmentation masks are processed using a deterministic rule-based parser that identifies anatomical structures, derives findings from their spatial and semantic properties, and encodes them according to the ontology. Radiological reports, instead, are processed through an LLM-based pipeline that decomposes each report into individual statements and maps them to ontology-defined findings and attributes. Finally, the information extracted from the two sources is merged into a unified graph, consolidating the overlapping findings while preserving their provenance. Report extraction, mapping, and merging are performed using Claude Opus 5.5.

Once constructed, each patient graph is validated against the defined SHACL constraints to identify potential inconsistencies between annotation sources, as shown in~\cref{fig:patient_graph_pipeline}. Since constraint violations do not identify the incorrect source, clinicians review flagged discrepancies, correct masks and/or reports, and update patient graphs to provide a clinically reviewed foundation for ToothFairy-VQA. SHACL validation flagged 1,023 violations out of 40,571 findings across 622 patient graphs. Clinical adjudication confirmed 662 annotation errors, resulting in corrections to 222 segmentation masks and 194 radiological reports; 239 warnings required no source correction. The remaining 122 were duplicates or overlapping warnings.

\begin{figure*}[t]
    \centering
    \includegraphics[width=\textwidth]{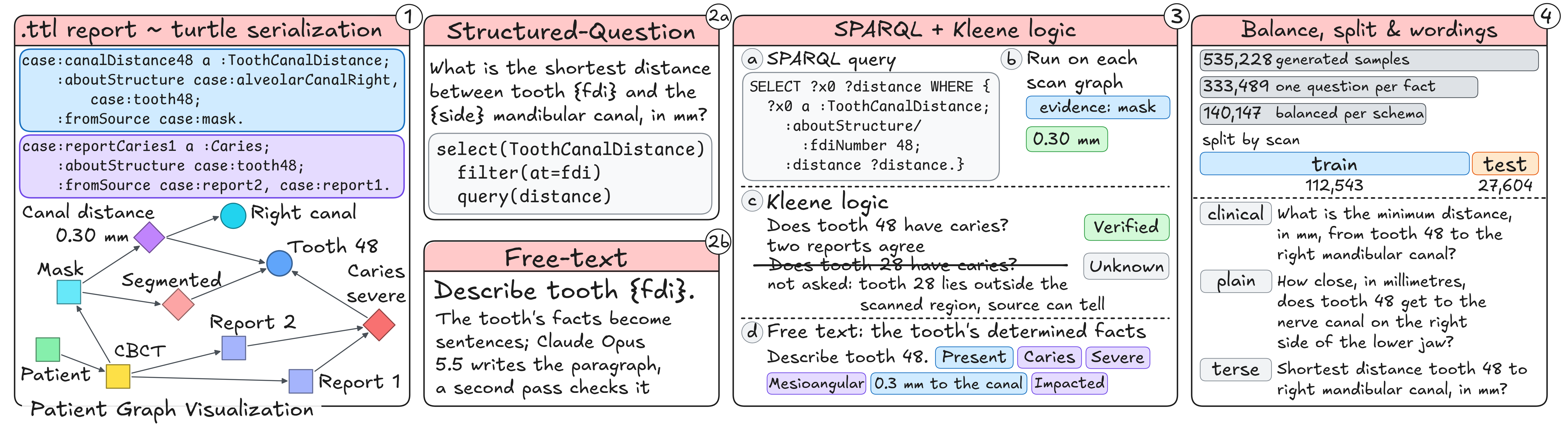}
    \caption{\textbf{Overview of question-answer generation.} Patient graphs support structured questions answered through SPARQL queries and Kleene logic, and free-text descriptions generated from atomic findings and verified for consistency. Candidate questions are filtered and balanced within scan-disjoint training and test splits, with alternative wordings spanning clinical, plain, and terse styles.}
    \label{fig:vqa_pipeline}
\end{figure*}
\section{ToothFairy-VQA Dataset}
\label{sec:dataset}

ToothFairy-VQA comprises 140,147 question-answer pairs derived from the patient graphs of 622 CBCT scans described in
\cref{subsec:graph}. Each question-answer pair is grounded in information stored in the corresponding graph, allowing reference answers to be systematically derived rather than manually annotated, thus no clinical finding is written from scratch. \Cref{fig:vqa_pipeline} summarizes the question-answer generation pipeline.

\subsection{Question taxonomy}
\label{sec:taxonomy}

We first define 80 \textit{question schemas}, each specifying a parameterized query over the patient graph, expressed through 97 natural-language \textit{templates}, such as ``Is tooth $t$ present?''.
Each schema is classified along two complementary axes: its clinical subject and the ability required to answer it (\cref{fig:dataset_distribution}).
The first defines 16 thematic families, covering tooth anatomy, restorations, spatial relationships, clinical findings, and other aspects of maxillofacial imaging. The second organizes questions into six tiers, each corresponding to the skill associated with the answer of the question: 
\textit{recognition}, identifying the presence or identity of structures and findings; \textit{localization}, determining their position through tooth identifiers or 3D bounding boxes; \textit{measurement}, estimating sizes and distances; \textit{relational and compositional} reasoning, involving comparisons, spatial relationships, and multi-step reasoning; \textit{clinical assessment}, evaluating clinical attributes and classifications; and
\textit{synthesis}, producing free-text descriptions from multiple findings.

Questions, as shown in~\cref{fig:vqa_pipeline} steps \textit{2a} and \textit{2b}, are divided into \emph{structured} and \emph{free-text} types. Structured questions have reference answers in nine predefined formats, each evaluated using a type-specific metric (see \cref{sec:benchmark}). Boolean and choice questions are \emph{closed-ended}, requiring a selection among predefined options, while the remaining types require generating tooth identifiers in FDI notation, sets of teeth, counts, measurements, or 3D bounding boxes. Some questions also provide a bounding box as input derived from segmentation masks and normalized to the scan dimensions, making them independent of model input resolution. More generally, all spatial coordinates follow the anatomical orientation specified by the scan header, which is LAS (Left–Anterior–Superior) in ToothFairy4. Free-text questions, that include 11 schemas, instead require clinical descriptions of teeth, jaws, or anatomical regions. 

\subsection{Answers from the patient graph}
\label{sec:answers}

Each question schema defines a sequence of graph operations, \eg{}, selection, filtering, relation traversal, counting, and comparison, compiled into a SPARQL~\cite{sparql} query and executed on each patient graph for every valid combination of parameters. Facts follow three-valued logic, \ie{}, true, false, or unknown, with logical operations evaluated using Kleene logic (step 3 of~\cref{fig:vqa_pipeline}). Questions are generated only when their answers can be determined. For example, the absence of a crown cannot be inferred from a report that does not mention it when segmentation evidence is unavailable.

Negative answers require particular care, since the absence of a finding in a report does not imply its absence in the scan. We therefore generate negative answers only when absence is explicitly annotated, logically implied by another finding, or inferred from a source known to provide complete coverage of the relevant structures and region (for further details see the \supp{}). 
Each question records its supporting finding and source of provenance, while findings flagged as inconsistent across sources by SHACL validation are excluded.

Applying the question-generation schemas described above to the patient graphs yields 535,228 candidate questions, which are subsequently filtered and balanced to remove redundancy and mitigate answer biases, including questions answerable from dental anatomy alone (\cref{sec:balancing}).

\subsection{Splits, balancing and wordings}
\label{sec:balancing}

\smallskip \noindent \textbf{Splits.}
We partition the scans into 80\% training (498) and 20\% test (124) sets, stratified by scanner and institution of origin\footnote{For details on the ToothFairy4 CBCT dataset, see {\footnotesize \url{https://ditto.ing.unimore.it/toothfairyvqa/}}.}. All questions associated with a given scan are assigned to the same split.

\smallskip \noindent \textbf{Balancing.}
We balance each split independently through a multi-step procedure. First, we remove redundant questions, retaining only one formulation per fact and scan, excluding negations, mutually exclusive alternatives, and equivalent formulations. Following~\cite{Hudson2019GQA}, we then balance answer frequencies per question text, ensuring that the most frequent answer does not exceed the second most frequent. We also exclude questions answerable from anatomy alone to prevent models from relying on prior knowledge rather than image evidence, 
and finally, each schema is capped at 15,000 questions. This reduces the accuracy of an oracle question-only baseline, which selects the most frequent answer per text from the test set, from 80\% to 39\% (excluding boxes, distances, and free text), demonstrating a substantial reduction in exploitable answer-frequency biases~\cite{Goyal2017}.

Overall, filtering reduces 535,228 generated candidates to 140,147 questions (112,543 training; 27,604 test). The complete generation code, enabling the creation of additional questions for larger training sets, is publicly available at {\footnotesize \url{https://github.com/AImageLab-zip/ToothFairyVQA-Ontology}}.

\smallskip \noindent \textbf{Wordings.}
Each of the 97 question templates has up to nine wordings across three styles (clinical, plain, and terse): the original and eight alternatives generated by Claude Opus 5.5. All rewordings preserve the original template slots and semantics, ensuring unchanged answers. A separate LLM verification pass checked their equivalence, with flagged formulations subsequently revised. All templates and their rewordings were further validated by clinicians. Seven wordings are shared across training and test sets, while two are held out for 25\% of the test questions in each schema (6,874 questions), assessing generalization to unseen question formulations. Each question also includes a full-sentence answer, although evaluation relies on the structured answer.

\subsection{Free-text descriptions}
\label{sec:freetext}

The 11 free-text schemas request descriptions of a jaw, a tooth (identified by FDI or bounding box), restorations, fillings and lesions within a jaw, impacted teeth, the mandibular canal, maxillary sinus, jawbone, or periodontal status. For each anatomical region, facts extracted from the patient graph are rendered as atomic reference sentences, which Claude Opus 5.5 combines into a report-style paragraph. A second, independent call to the same model, combined with rule-based numerical checks (\eg{}, FDI tooth numbers and distances in mm), verifies that all findings are preserved without introducing unsupported information. Descriptions failing verification are regenerated up to three times before being discarded. A small proportion of descriptions containing only explicit normal or negative findings, with no pathological or treatment-related findings, is retained to discourage models from systematically reporting abnormalities. The resulting free-text subset comprises 7,287 training and 1,980 test descriptions, averaging 3.5 findings and 17.5 words each.

\section{ToothFairy-Bench}
\label{sec:benchmark}
In this section, we introduce ToothFairy-Bench, an evaluation protocol designed to handle the evaluation of different structured answer types using deterministic metrics and free-text answers by assessing the clinical content of generated descriptions, as summarized in Table~\ref{tab:answer_types}.

\subsection{Structured-Answer Evaluation}

ToothFairy-VQA includes nine structured answer types, each associated with a canonical output representation and a task-specific metric rather than simple textual matching (see Table~\ref{tab:answer_types}). Boolean, FDI and multiple-choice answers are scored by exact-match accuracy.
Counts and distances are scored by the mean absolute error (MAE, in mm for distances).
Bounding boxes are scored by the 3D intersection over union (3D IoU) with the reference box.
List answers are compared as sets: set F1, span F1 and item F1 score FDI sets, FDI spans
and tooth-attribute pairs, respectively, and an element counts as correct only if it exactly
matches the reference (both span endpoints, or the tooth with its full attribute set). Detailed metric formulations are provided in the \supp{}.

\smallskip \noindent \textbf{Answer formatting.}
Following the common practice of explicitly constraining the expected response format in VQA evaluation~\cite{Liu2024llava15}, each question is augmented with an answer-type-specific instruction and the model is required to terminate its response with \texttt{ANSWER: <answer>}. Boolean questions request \emph{yes} or \emph{no}, counts a whole number, FDI questions a tooth identifier, and multiple-choice questions the corresponding option letter. Localization answers are given as six bounding-box coordinates $(x_{\min}, y_{\min}, z_{\min}, x_{\max}, y_{\max}, z_{\max})$, normalized to $[0,1]$ along the three CBCT volume axes. Multiple-choice options are deterministically shuffled to avoid positional answer biases.

\smallskip \noindent \textbf{Answer parsing.}
Generated responses may deviate from the requested format despite expressing an unambiguous answer. Following~\cite{yue2024mmmu, Liu2024mmbench}, ToothFairy-Bench adopts a two-stage procedure. The content following the final \texttt{ANSWER:} is first processed by a strict, regular-expression-based parser that accepts the canonical representation requested in the prompt. If this fails, an LLM fallback is used only to rewrite the model's response into the expected format. The fallback receives the question and model response but never the reference answer, and its output must again pass the strict parser before being accepted.

This design separates answer extraction from evaluation: the LLM can normalize the representation of a prediction but cannot determine whether it is correct. The benchmark records whether each prediction was parsed directly, recovered through the LLM fallback, or remained unreadable.

\begin{table}[t]
    \centering
    \footnotesize
    \setlength{\tabcolsep}{10pt}
    \caption{Answer types, output formats, and evaluation metrics in ToothFairy-Bench.}
    \begin{tabularx}{\linewidth}{@{}l>{\raggedright\arraybackslash}Xl@{}}
    \toprule
    \textbf{Answer type} & \textbf{Expected output} & \textbf{Metric} \\
    \midrule
    Yes/No         & Yes / No                    & Accuracy \\
    FDI            & Tooth ID (ISO 3950~\cite{iso3950})   & Accuracy \\
    Choice         & Option                      & Accuracy \\
    Count          & Integer                     & MAE \\
    Distance         & Decimal (mm)               & MAE \\
    Box            & 6 normalized coordinates    & 3D IoU \\
    FDI set        & Set of tooth IDs               & Set F1 \\
    Span set       & Span of tooth IDs          & Span F1 \\
    Choice set     & Tooth ID-attribute pairs      & Item F1 \\
    Free text & String & GREEN~\cite{GREEN} \\
    \bottomrule
    \end{tabularx}
    \label{tab:answer_types}
\end{table}

\subsection{Free-Text Evaluation}
\label{subsec:freetext_eval}

Free-text questions require models to synthesize multiple clinical findings into natural-language descriptions, for which lexical similarity is not a reliable proxy for clinical correctness. Metrics such as BLEU, ROUGE, and METEOR primarily reward surface overlap and may therefore penalize semantically equivalent formulations while remaining relatively insensitive to clinically critical changes, such as negation, an incorrect tooth identifier, or an altered finding attribute. Similar limitations have been reported in radiology report evaluation, where conventional natural-language metrics show limited agreement with radiologist-assessed errors~\cite{yu2023evaluating,GREEN}. Given its explicit modeling of clinically significant factual errors and their categories, we adopt GREEN~\cite{GREEN} as the free-text evaluation metric. 

In our setting, GREEN compares the candidate answer with the atomic findings underlying the reference description and determines which findings are correctly matched and which constitute clinically relevant errors. We retain four error categories applicable to ToothFairy-VQA: \emph{false findings}, \emph{missing findings}, \emph{incorrect anatomical location}, and \emph{incorrect severity or attributes}. Normal statements that do not contradict the reference and statements outside the scope of the question are recorded separately and do not affect the score. 
If $m$ denotes the number of matched findings and $s$ the number of clinically significant errors, the final score is computed as $\mathrm{GREEN} = m/(m+s)$. Explicit normal and negative findings are included among the reference findings and contribute to the matched-finding count \(m\). Consequently, a correct description of a normal region can receive a full score.

\definecolor{zsbg}{HTML}{FFFFFF}
\definecolor{blindbg}{HTML}{E7DDF7}
\definecolor{ftbg}{HTML}{CEC0ED}

\begin{table*}[t]
\centering
\caption{Performance of 3D VLMs on ToothFairy-Bench by answer type.
Accuracy, F1, 3D IoU, and GREEN are reported in \% ($\uparrow$);
MAE ($\downarrow$) is reported for counts and distances (mm).
Rows indicate \textbf{Zero-shot} (white),
\textcolor[HTML]{8060B0}{\textbf{Blind}}, and
\textcolor[HTML]{59349B}{\textbf{Fine-tuned}} settings.
For Zero-shot, answers the rule-based parser cannot read are passed to an LLM parser;
parentheses show the percentage of parseable answers
and the score on those answers; -- indicates less than 10\% parseability.
Bold indicates the best result per metric within each model.}
\label{tab:main_answer_types}

\begingroup
\footnotesize
\setlength{\tabcolsep}{4pt}

\newcommand{\modelname}[1]{%
    \multirow[c]{-3}{*}{\raisebox{6pt}{#1}}%
}

\newcommand{\zs}[2]{%
    \begin{tabular}[t]{@{}c@{}}
        #1\\[-3pt]
        {\fontsize{7}{9}\selectfont(#2)}
    \end{tabular}%
}

\begin{tabular}{@{}l@{\hspace{6pt}}cccccccccc@{}}
\toprule
&
\multicolumn{3}{c}{\textbf{Accuracy (\%) $\uparrow$}} &
\multicolumn{2}{c}{\textbf{MAE $\downarrow$}} &
\multicolumn{3}{c}{\textbf{F1 (\%) $\uparrow$}} &
\textbf{3D IoU $\uparrow$} &
\textbf{GREEN $\uparrow$} \\

\cmidrule(lr){2-4}
\cmidrule(lr){5-6}
\cmidrule(lr){7-9}
\cmidrule(lr){10-10}
\cmidrule(l){11-11}

\textbf{Model}
& \textbf{Yes/No} & \textbf{FDI} & \textbf{Choice}
& \textbf{Count} & \textbf{Distance}
& \textbf{FDI set} & \textbf{Span set} & \textbf{Choice set}
& \textbf{Box} & \textbf{Free text} \\

& 10,489 & 3,889 & 3,753
& 1,371 & 532
& 760 & 74 & 54
& 4,702 & 1,980 \\

\midrule

\cellcolor{white}
& \zs{46.6}{91\%; 51.0}
& \zs{2.6}{74\%; 3.5}
& \zs{29.6}{100\%; 29.6}
& \zs{2.18}{66\%; 2.18}
& --
& \zs{14.1}{35\%; 40.6}
& \zs{33.8}{62\%; 54.3}
& \zs{14.8}{48\%; 30.8}
& \zs{0.2}{30\%; 0.6}
& 7.8 \\

\rowcolor{blindbg}
\cellcolor{white}
& 69.6 & 73.9 & 80.0
& 0.95 & 1.66
& 49.5 & 41.3 & 40.1
& 21.8 & 35.2 \\

\rowcolor{ftbg}
\cellcolor{white}\modelname{Med3DVLM}
& \textbf{80.0} & \textbf{86.6} & \textbf{82.4}
& \textbf{0.47} & \textbf{1.57}
& \textbf{65.5} & \textbf{60.7} & \textbf{54.9}
& \textbf{32.6} & \textbf{39.6} \\

\midrule

\cellcolor{white}
& --\vphantom{\zs{15.0}{29\%; 52.4}}
& \zs{0.2}{15\%; 1.0}
& --
& -- & --
& -- & -- & --
& -- & -- \\

\rowcolor{blindbg}
\cellcolor{white}
& 67.7 & 75.1 & 78.0
& 0.99 & 1.63
& 53.8 & 43.3 & \textbf{42.9}
& 22.3 & 34.8 \\

\rowcolor{ftbg}
\cellcolor{white}\modelname{RadFM}
& \textbf{75.1} & \textbf{82.2} & \textbf{79.4}
& \textbf{0.60} & \textbf{1.55}
& \textbf{60.2} & \textbf{47.0} & 39.2
& \textbf{27.8} & \textbf{37.7} \\

\midrule

\cellcolor{white}
& \zs{45.9}{92\%; 50.0}
& \zs{2.4}{55\%; 4.3}
& \zs{25.8}{99\%; 26.0}
& \zs{3.01}{68\%; 3.01}
& \zs{2.93}{58\%; 2.93}
& \zs{3.9}{19\%; 20.1}
& \zs{10.8}{32\%; 33.3}
& \zs{0.0}{41\%; 0.0}
& \zs{0.2}{32\%; 0.6}
& 6.3 \\

\rowcolor{blindbg}
\cellcolor{white}
& 67.7 & 73.8 & 35.9
& 0.89 & 1.63
& 49.7 & 44.7 & 40.1
& 22.1 & 35.1 \\

\rowcolor{ftbg}
\cellcolor{white}\modelname{M3D-LaMed}
& \textbf{78.7} & \textbf{81.0} & \textbf{41.1}
& \textbf{0.49} & \textbf{1.52}
& \textbf{64.1} & \textbf{56.1} & \textbf{46.6}
& \textbf{29.4} & \textbf{38.9} \\

\midrule

\cellcolor{white}
& \zs{50.4}{100\%; 50.4}
& \zs{0.3}{12\%; 2.8}
& \zs{28.6}{100\%; 28.6}
& \zs{1.94}{100\%; 1.94}
& \zs{3.04}{100\%; 3.04}
& \zs{8.2}{20\%; 42.1}
& \zs{25.7}{76\%; 33.9}
& \zs{\textbf{48.1}}{98\%; 49.1}
& \zs{0.5}{93\%; 0.5}
& 14.1 \\

\rowcolor{blindbg}
\cellcolor{white}
& 52.9 & 74.8 & 79.1
& 1.29 & 1.67
& 40.7 & 21.2 & \textbf{48.1}
& 16.8 & 35.7 \\

\rowcolor{ftbg}
\cellcolor{white}\modelname{CT-CHAT}
& \textbf{73.4} & \textbf{75.8} & \textbf{79.6}
& \textbf{0.69} & \textbf{1.55}
& \textbf{57.4} & \textbf{48.8} & 39.2
& \textbf{23.6} & \textbf{36.7} \\

\bottomrule
\end{tabular}
\endgroup
\end{table*}

\smallskip \noindent \textbf{Clinician-calibrated GREEN.}
Since the original GREEN prompt was developed for general radiology reports rather than maxillofacial CBCT, we calibrate it against clinician-reviewed evaluations. We generate 500 candidate answers using Claude Sonnet 5.5 and initially evaluate them using the original GREEN formulation with GPT-6 Luna. Clinicians subsequently review and correct the matched findings and error categories, producing reference evaluations for prompt optimization.

The resulting annotations are split into 350 training, 75 validation, and 75 held-out test examples. We optimize the evaluator prompt using GEPA~\cite{agrawal2026gepa}, with Claude Opus 5.5 as the prompt-refinement model and agreement with the clinician annotations as the optimization objective. On the held-out set of 75 candidate answers, the final optimized prompt achieves 93\% agreement with the clinician annotations in identifying and assigning errors to the correct category. Once optimized, the prompt and evaluator configuration are frozen and used throughout ToothFairy-Bench.

\section{Empirical Evaluation}
\label{sec:evaluation}

\subsection{Baselines and experimental setup}
We evaluate four open 3D medical vision-language models with released weights:
Med3DVLM~\cite{Xin2025med3dvlm} (DCFormer + Qwen2.5-7B), RadFM~\cite{Wu2025radfm} (3D ViT + Llama-13B),
M3D-LaMed~\cite{Bai2024m3d} (M3D-CLIP 3D ViT + Llama-2-7B) and CT-CHAT~\cite{Hamamci2026ctchat} (CT-CLIP CT-ViT + Llama-3.1-8B). They differ in pretraining data: whole-body CT for Med3DVLM and M3D-LaMed, multimodal 2D/3D medical imaging for RadFM, and chest CT for CT-CHAT. None of the models has been specifically trained on dental CBCT. 

Each model is evaluated in three settings: \textit{zero-shot}, using the released checkpoint, \textit{fine-tuned}, using the ToothFairy-VQA training split, and \textit{blind}, following the same fine-tuning procedure but replacing all input volumes with zeros to assess reliance on linguistic priors. All models follow a shared training protocol while preserving their original architectures and input formats. The vision encoders are frozen, the projection modules are fully trained, and the LLMs are adapted using LoRA. Fine-tuning uses AdamW for two epochs on a single NVIDIA RTX PRO 6000 GPU (96\,GB), with a learning rate of $5\times10^{-5}$, a batch size of 8 with 2 gradient accumulation steps and a standard autoregressive cross-entropy loss. Each model receives the entire CBCT volume resized to its required input dimensions, with model-specific preprocessing. All evaluations use ToothFairy-Bench (\cref{sec:benchmark}), with further implementation details and configurations provided in the \supp{}.

\subsection{Results and discussion}
\label{subsec:results}
Table~\ref{tab:main_answer_types} compares the four models across zero-shot, blind, and fine-tuned settings. Performance generally follows the trend zero-shot $\ll$ blind $<$ fine-tuned, except for the sparsely represented choice-set category. This highlights the limited zero-shot transfer of existing 3D medical VLMs to dental CBCT, the effectiveness of ToothFairy-VQA for adaptation, and the contribution of visual information beyond linguistic priors.

\smallskip \noindent \textbf{Zero-shot.}
Without training on dental CBCT or the required answer formats, models frequently produce free-form responses that cannot be parsed directly. ToothFairy-Bench therefore applies an LLM fallback parser when rule-based parsing fails, and Table~\ref{tab:main_answer_types} reports both the resulting parseability rate and performance on parseable answers in parentheses. Even among these, yes/no accuracy is near 50--51\% on parseable answers, multiple-choice accuracy reaches only 26--30\%, and localization and tooth-set predictions are rarely correct. 
LLM-assisted parsing substantially improves answer recovery but yields limited accuracy gains. For Med3DVLM and M3D-LaMed, which benefit most, average parseability nearly doubles from 39\% to 73\%.

Failure patterns vary across models. Med3DVLM and M3D-LaMed often describe unrelated anatomy or generate invalid numbers. CT-CHAT achieves the highest parseability at 83\%, but remains biased toward chest CT, while RadFM produces empty responses or special tokens for 82\% of closed-ended questions, preventing reliable zero-shot evaluation. Its strong fine-tuned performance suggests a prompting-related generation issue rather than a lack of task capability.

\smallskip \noindent \textbf{Blind controls and the role of visual information.}
Despite receiving zeroed volumes, blind models achieve relatively high performance on several answer types, revealing exploitable linguistic and spatial priors. Although yes/no labels are globally balanced, tooth-presence probabilities depend on FDI identifiers. Similarly, normalized bounding-box coordinates allow blind models to infer tooth positions, reaching 74--75\% FDI accuracy without visual input.

Nevertheless, fine-tuning with images improves substantially over blind controls. 
Averaged across all four models, the largest gains over blind controls occur in tooth spans (+15.5), tooth sets (+13.4), yes/no questions (+12.3), 3D localization (+7.6), and tooth identification (+7.0). Counting errors also decrease substantially, while improvements in multiple-choice answers and distance estimation are smaller. Thus, despite strong linguistic priors, visual evidence remains important for accurate volumetric understanding.

\smallskip \noindent \textbf{Remaining limitations and generalization to unseen wording.}
Despite these improvements, existing VLMs still face challenges. Localization remains difficult, with a best 3D IoU of 32.6\%, while distance estimation improves only marginally over blind controls. Performance decreases for more complex answers, from 57--66\% F1 on tooth sets to 47--61\% on spans, with no gains on tooth-attribute sets for RadFM and CT-CHAT. Free-text gains are also modest, with GREEN improving by only 1--4 points over blind controls, suggesting continued reliance on linguistic priors and limited ability to generate accurate clinical descriptions. 

Performance on the 6,874 questions with unseen wordings is comparable to that on seen ones, indicating generalization beyond memorized templates. Further breakdowns by question tier and family are provided in the \supp{}.

\section{Conclusion and Limitations}

We introduced ToothFairy-VQA, comprising 140,147 question-answer pairs from 622 maxillofacial CBCT scans, generated through an ontology-driven pipeline that integrates segmentation masks and radiology reports into patient knowledge graphs. These graphs support clinician-guided correction of annotation inconsistencies and systematic generation of verifiable question-answer pairs.
Together with ToothFairy-Bench, the dataset provides a framework for training and evaluating 3D dental VLMs across diverse clinical tasks.
Experiments with four models demonstrate the effectiveness of fine-tuning on our dataset and the importance of visual information, while revealing some reliance on linguistic priors and challenges in localization, measurement, and clinical description generation.
While question coverage is limited by the available annotations and currently focuses on CBCT, the extensible ontology-driven pipeline can accommodate additional sources and modalities, such as intraoral scans registered to the CBCT volume~\cite{Veronese2026registration}, enabling broader coverage of clinical findings and treatments in future work.

\section*{LLM Usage Statement}
Claude Code (Claude Opus 5.5) assisted software development, while Claude Opus 5.5 and GPT-6 Astra supported manuscript editing. LLMs were also used for report extraction and merging, question rewording, free-text reference generation and verification, answer parsing, and GREEN calibration, as detailed in Sections~3--5. Clinicians validated the ontology and question wordings, resolved annotation inconsistencies, and corrected GREEN reference evaluations. All AI-assisted content was verified by the authors, who take full responsibility for the work.

{
\small
\bibliographystyle{ieeenat_fullname}
\bibliography{main}

\begin{thebibliography}{59}
\providecommand{\natexlab}[1]{#1}
\providecommand{\url}[1]{\texttt{#1}}
\expandafter\ifx\csname urlstyle\endcsname\relax
  \providecommand{\doi}[1]{doi: #1}\else
  \providecommand{\doi}{doi: \begingroup \urlstyle{rm}\Url}\fi

\bibitem[Agrawal et~al.(2026)Agrawal, Tan, Soylu, Ziems, Khare, Opsahl-Ong,
  Singhvi, Shandilya, Ryan, Jiang, et~al.]{agrawal2026gepa}
Lakshya~A. Agrawal, Shangyin Tan, Dilara Soylu, Noah Ziems, Rishi Khare, Krista
  Opsahl-Ong, Arnav Singhvi, Herumb Shandilya, Michael~J. Ryan, Meng Jiang,
  et~al.
\newblock {GEPA: Reflective Prompt Evolution Can Outperform Reinforcement
  Learning}.
\newblock In \emph{{The Fourteenth International Conference on Learning
  Representations}}, 2026.

\bibitem[Antol et~al.(2015)Antol, Agrawal, Lu, Mitchell, Batra, Zitnick, and
  Parikh]{Antol2015VQA}
Stanislaw Antol, Aishwarya Agrawal, Jiasen Lu, Margaret Mitchell, Dhruv Batra,
  C.~Lawrence Zitnick, and Devi Parikh.
\newblock {VQA: Visual Question Answering}.
\newblock In \emph{{2015 IEEE International Conference on Computer Vision
  (ICCV)}}, 2015.

\bibitem[Bae et~al.(2023)Bae, Kyung, Ryu, Cho, Lee, Kweon, Oh, Ji, Chang, Kim,
  and Choi]{Bae2023}
Seongsu Bae, Daeun Kyung, Jaehee Ryu, Eunbyeol Cho, Gyubok Lee, Sunjun Kweon,
  Jungwoo Oh, Lei Ji, Eric~I. Chang, Tackeun Kim, and Edward Choi.
\newblock {EHRXQA: A Multi-Modal Question Answering Dataset for Electronic
  Health Records with Chest X-ray Images}.
\newblock In \emph{{Advances in Neural Information Processing Systems}}, 2023.

\bibitem[Bai et~al.(2024)Bai, Du, Huang, Meng, and Zhao]{Bai2024m3d}
Fan Bai, Yuxin Du, Tiejun Huang, Max Q.-H. Meng, and Bo Zhao.
\newblock {M3D: Advancing 3D Medical Image Analysis with Multi-Modal Large
  Language Models}.
\newblock \emph{{arXiv preprint arXiv:2404.00578}}, 2024.

\bibitem[Beckett et~al.(2014)Beckett, Berners-Lee, Prud'hommeaux, and
  Carothers]{Turtle}
David Beckett, Tim Berners-Lee, Eric Prud'hommeaux, and Gavin Carothers.
\newblock {RDF 1.1 Turtle: Terse RDF Triple Language}.
\newblock {W3C Recommendation}, World Wide Web Consortium (W3C), 2014.

\bibitem[Benavides et~al.(2026)Benavides, Krecioch, Allareddy, Buchanan, Keels,
  Mascarenhas, Duong, O'Brien, Ziegler, Lipman, Connolly, Cevidanes, Cordell,
  Elangovan, Fouad, González-Cabezas, Huja, Kademani, Khan, Malik, Pannu,
  Peacock, Ramos, Rios, Sedghizadeh, Romero-Reyes, Hawkins, Sarvas, and
  Yepes]{Benavides2026}
Erika Benavides, Joseph~R. Krecioch, Trishul Allareddy, Allison Buchanan,
  Martha~Ann Keels, Ana~Karina Mascarenhas, Mai-Ly Duong, Kelly~K. O'Brien,
  Kathleen~M. Ziegler, Ruth~D. Lipman, Roger~T. Connolly, Lucia Cevidanes,
  Kitrina Cordell, Satheesh Elangovan, Ashraf~F. Fouad, Carlos
  González-Cabezas, Sarandeep~Singh Huja, Deepak Kademani, Asma Khan, Anchal
  Malik, Darshanjit Pannu, Zachary~S. Peacock, Mario Ramos, Hector~F. Rios,
  Parish Sedghizadeh, Marcela Romero-Reyes, James Hawkins, Elise~Watson Sarvas,
  and Juan Yepes.
\newblock {American Dental Association and American Academy of Oral and
  Maxillofacial Radiology patient selection for dental radiography and
  cone-beam computed tomography: Clinical recommendations}.
\newblock \emph{{The Journal of the American Dental Association}}, 157, 2026.

\bibitem[Bolelli et~al.(2025{\natexlab{a}})Bolelli, Lumetti, Vinayahalingam,
  Di~Bartolomeo, Pellacani, Marchesini, van Nistelrooij, van Lierop, Xi, Liu,
  Xin, Yang, Wang, Wang, Xu, Cui, Wodzinski, M{\"u}ller, Kirchhoff, Rokuss,
  Maier-Hein, Han, Kim, Ahn, Szczepa{\'n}ski, Grzeszczyk, Korzeniowski,
  Caselles-Ballester, Burgos-Artizzu, Prados~Carrasco, Berg{\'e}, van Ginneken,
  Anesi, and Grana]{ToothFairy}
Federico Bolelli, Luca Lumetti, Shankeeth Vinayahalingam, Mattia Di~Bartolomeo,
  Arrigo Pellacani, Kevin Marchesini, Niels van Nistelrooij, Pieter van Lierop,
  Tong Xi, Yusheng Liu, Rui Xin, Tao Yang, Lisheng Wang, Haoshen Wang, Chenfan
  Xu, Zhiming Cui, Marek Wodzinski, Henning M{\"u}ller, Yannick Kirchhoff,
  Maximilian~R. Rokuss, Klaus Maier-Hein, Jaehwan Han, Wan Kim, Hong-Gi Ahn,
  Tomasz Szczepa{\'n}ski, Michal~K. Grzeszczyk, Przemyslaw Korzeniowski, Vicent
  Caselles-Ballester, Xavier~Paolo Burgos-Artizzu, Ferran Prados~Carrasco,
  Stefaan Berg{\'e}, Bram van Ginneken, Alexandre Anesi, and Costantino Grana.
\newblock {Segmenting the Inferior Alveolar Canal in CBCT Volumes: The
  ToothFairy Challenge}.
\newblock \emph{{IEEE Transactions on Medical Imaging}}, 44,
  2025{\natexlab{a}}.

\bibitem[Bolelli et~al.(2025{\natexlab{b}})Bolelli, Marchesini, van
  Nistelrooij, Lumetti, Pipoli, Ficarra, Vinayahalingam, and
  Grana]{ToothFairy2a}
Federico Bolelli, Kevin Marchesini, Niels van Nistelrooij, Luca Lumetti,
  Vittorio Pipoli, Elisa Ficarra, Shankeeth Vinayahalingam, and Costantino
  Grana.
\newblock {Segmenting Maxillofacial Structures in CBCT Volumes}.
\newblock In \emph{{2025 IEEE/CVF Conference on Computer Vision and Pattern
  Recognition (CVPR)}}, 2025{\natexlab{b}}.

\bibitem[Bolelli et~al.(2026)Bolelli, Lumetti, van Nistelrooij, Vinayahalingam,
  Di~Bartolomeo, Marchesini, Pellacani, Candeloro, Rosati, Xi, Isensee,
  Kirchhoff, Kr{\"a}mer, Rokuss, Ulrich, Maier-Hein, Jiang, Liu, Wang, Wang,
  Chen, Cui, Shi, Pan, Liang, Ma, Konukoglu, Wodzinski, M{\"u}ller, Mai, Dang,
  Bhandary, Grosu, Berg{\'e}, Anesi, and Grana]{ToothFairy2b}
Federico Bolelli, Luca Lumetti, Niels van Nistelrooij, Shankeeth
  Vinayahalingam, Mattia Di~Bartolomeo, Kevin Marchesini, Arrigo Pellacani,
  Ettore Candeloro, Gabriele Rosati, Tong Xi, Fabian Isensee, Yannick
  Kirchhoff, Lars Kr{\"a}mer, Maximilian Rokuss, Constantin Ulrich, Klaus
  Maier-Hein, Yuxian Jiang, Yusheng Liu, Lisheng Wang, Haoshen Wang, Siyu Chen,
  Zhiming Cui, Pengcheng Shi, Zhaohong Pan, Xiaokun Liang, Qi Ma, Ender
  Konukoglu, Marek Wodzinski, Henning M{\"u}ller, Haipeng Mai, Xiaobing Dang,
  Shrajan Bhandary, Radu Grosu, Stefaan Berg{\'e}, Alexandre Anesi, and
  Costantino Grana.
\newblock {Multi-structure segmentation in CBCT volumes: The ToothFairy2
  challenge}.
\newblock \emph{{Medical Image Analysis}}, 112, 2026.

\bibitem[Chen et~al.(2025)Chen, Xiao, Bassi, Zhou, Er, Hamamci, Zhou, and
  Yuille]{Chen2025}
Yixiong Chen, Wenjie Xiao, Pedro R. A.~S. Bassi, Xinze Zhou, Sezgin Er,
  Ibrahim~Ethem Hamamci, Zongwei Zhou, and Alan Yuille.
\newblock {Are Vision Language Models Ready for Clinical Diagnosis? A 3D
  Medical Benchmark for Tumor-centric Visual Question Answering}.
\newblock \emph{{arXiv preprint arXiv:2505.18915}}, 2025.

\bibitem[Cipriano et~al.(2022{\natexlab{a}})Cipriano, Allegretti, Bolelli,
  Di~Bartolomeo, Pollastri, Pellacani, Minafra, Anesi, and
  Grana]{Cipriano2022access}
Marco Cipriano, Stefano Allegretti, Federico Bolelli, Mattia Di~Bartolomeo,
  Federico Pollastri, Arrigo Pellacani, Paolo Minafra, Alexandre Anesi, and
  Costantino Grana.
\newblock {Deep Segmentation of the Mandibular Canal: A New 3D Annotated
  Dataset of CBCT Volumes}.
\newblock \emph{{IEEE Access}}, 10, 2022{\natexlab{a}}.

\bibitem[Cipriano et~al.(2022{\natexlab{b}})Cipriano, Allegretti, Bolelli,
  Pollastri, and Grana]{Cipriano2022cvpr}
Marco Cipriano, Stefano Allegretti, Federico Bolelli, Federico Pollastri, and
  Costantino Grana.
\newblock {Improving Segmentation of the Inferior Alveolar Nerve through Deep
  Label Propagation}.
\newblock In \emph{{2022 IEEE/CVF Conference on Computer Vision and Pattern
  Recognition (CVPR)}}, 2022{\natexlab{b}}.

\bibitem[Cyganiak et~al.(2014)Cyganiak, Wood, Lanthaler, Klyne, Carroll, and
  McBride]{RDF}
Richard Cyganiak, David Wood, Markus Lanthaler, Graham Klyne, Jeremy~J.
  Carroll, and Brian McBride.
\newblock {RDF 1.1 Concepts and Abstract Syntax}.
\newblock {W3C Recommendation}, World Wide Web Consortium (W3C), 2014.

\bibitem[Goyal et~al.(2017)Goyal, Khot, Summers-Stay, Batra, and
  Parikh]{Goyal2017}
Yash Goyal, Tejas Khot, Douglas Summers-Stay, Dhruv Batra, and Devi Parikh.
\newblock {Making the V in VQA Matter: Elevating the Role of Image
  Understanding in Visual Question Answering}.
\newblock In \emph{{2017 IEEE Conference on Computer Vision and Pattern
  Recognition (CVPR)}}, 2017.

\bibitem[Hamamci et~al.(2026)Hamamci, Er, Wang, Almas, Simsek, Esirgun, Dogan,
  Durugol, Hou, Shit, et~al.]{Hamamci2026ctchat}
Ibrahim~Ethem Hamamci, Sezgin Er, Chenyu Wang, Furkan Almas, Ayse~Gulnihan
  Simsek, Sevval~Nil Esirgun, Irem Dogan, Omer~Faruk Durugol, Benjamin Hou,
  Suprosanna Shit, et~al.
\newblock {Generalist foundation models from a multimodal dataset for 3D
  computed tomography}.
\newblock \emph{{Nature Biomedical Engineering}}, 10, 2026.

\bibitem[Hao et~al.(2025)Hao, Fan, Sun, Guo, Lin, Yang, Ai, Wong, Tang, and
  Hung]{Hao2025mmoral}
Jing Hao, Yuxuan Fan, Yanpeng Sun, Kaixin Guo, Lizhuo Lin, Jinrong Yang,
  Qi~Yong~H. Ai, Lun~M. Wong, Hao Tang, and Kuo~Feng Hung.
\newblock {Towards Better Dental AI: A Multimodal Benchmark and Instruction
  Dataset for Panoramic X-ray Analysis}.
\newblock In \emph{{Advances in Neural Information Processing Systems}}, 2025.

\bibitem[He et~al.(2020)He, Zhang, Mou, Xing, and Xie]{He2020}
Xuehai He, Yichen Zhang, Luntian Mou, Eric Xing, and Pengtao Xie.
\newblock {PathVQA: 30000+ Questions for Medical Visual Question Answering}.
\newblock \emph{{arXiv preprint arXiv:2003.10286}}, 2020.

\bibitem[Hitzler et~al.(2009)Hitzler, Kr{\"o}tzsch, Parsia, Patel-Schneider,
  and Rudolph]{OWL}
Pascal Hitzler, Markus Kr{\"o}tzsch, Bijan Parsia, Peter~F. Patel-Schneider,
  and Sebastian Rudolph.
\newblock {OWL 2 Web Ontology Language Primer}.
\newblock {W3C Recommendation}, World Wide Web Consortium (W3C), 2009.

\bibitem[Hogan(2020)]{sparql}
Aidan Hogan.
\newblock {SPARQL Query Language}.
\newblock In \emph{{The Web of Data}}. 2020.

\bibitem[Huang et~al.(2025)Huang, Xiao, He, Gao, Li, Zhang, Zhang, and
  Wang]{DentVFM}
Xinrui Huang, Fan Xiao, Dongming He, Anqi Gao, Dandan Li, Xiaofan Zhang,
  Shaoting Zhang, and Xudong Wang.
\newblock {Towards Generalist Intelligence in Dentistry: Vision Foundation
  Models for Oral and Maxillofacial Radiology}.
\newblock \emph{arXiv preprint arXiv:2510.14532}, 2025.

\bibitem[Hudson and Manning(2019)]{Hudson2019GQA}
Drew~A. Hudson and Christopher~D. Manning.
\newblock {GQA: A New Dataset for Real-World Visual Reasoning and Compositional
  Question Answering}.
\newblock In \emph{{2019 IEEE/CVF Conference on Computer Vision and Pattern
  Recognition (CVPR)}}, 2019.

\bibitem[{International Organization for Standardization}(2016)]{iso3950}
{International Organization for Standardization}.
\newblock {ISO} 3950:2016 {Dentistry} -- {Designation} system for teeth and
  areas of the oral cavity.
\newblock International Standard, 2016.

\bibitem[Jha et~al.(2026)Jha, Dutta, Paudel, Susladkar, Ghimire, Dhakal,
  Adhikari, Yadav, Nayak, Pawar, Chen, and Reynolds]{Jha2026dentiask}
Debesh Jha, Tapas~Kumar Dutta, Roshan Paudel, Onkar~Kishor Susladkar, Aashish
  Ghimire, Anupam Dhakal, Sabin Adhikari, Nand~Kumar Yadav, Deepak~Ranjan
  Nayak, Pravin Pawar, William C.~W. Chen, and Glenda Reynolds.
\newblock {DentiAsk: A VQA Benchmark for Multimodal Reasoning in Panoramic
  Dental Radiographs}.
\newblock \emph{{arXiv preprint arXiv:2607.08790}}, 2026.

\bibitem[Johnson et~al.(2017)Johnson, Hariharan, van~der Maaten, Fei-Fei,
  Zitnick, and Girshick]{Johnson2017clever}
Justin Johnson, Bharath Hariharan, Laurens van~der Maaten, Li Fei-Fei,
  C.~Lawrence Zitnick, and Ross Girshick.
\newblock {CLEVR: A Diagnostic Dataset for Compositional Language and
  Elementary Visual Reasoning}.
\newblock In \emph{{2017 IEEE Conference on Computer Vision and Pattern
  Recognition (CVPR)}}, 2017.

\bibitem[Lau et~al.(2018)Lau, Gayen, Ben~Abacha, and Demner-Fushman]{Lau2018}
Jason~J. Lau, Soumya Gayen, Asma Ben~Abacha, and Dina Demner-Fushman.
\newblock {A dataset of clinically generated visual questions and answers about
  radiology images}.
\newblock \emph{Scientific Data}, 5, 2018.

\bibitem[Li et~al.(2023)Li, Wong, Zhang, Usuyama, Liu, Yang, Naumann, Poon, and
  Gao]{Li2023llava-med}
Chunyuan Li, Cliff Wong, Sheng Zhang, Naoto Usuyama, Haotian Liu, Jianwei Yang,
  Tristan Naumann, Hoifung Poon, and Jianfeng Gao.
\newblock {LLaVA-Med: Training a Large Language-and-Vision Assistant for
  Biomedicine in One Day}.
\newblock In \emph{{Advances in Neural Information Processing Systems}}, 2023.

\bibitem[Li et~al.(2026)Li, Liu, Liu, Hung, Yeung, Liu, Yuan, and
  Chen]{PanDent2026}
Xiaohan Li, Xinyu Liu, Chang Liu, Kuofeng Hung, Sum Wing~Au Yeung, Jun Liu,
  Yixuan Yuan, and Hui Chen.
\newblock {PanDent: Toward Comprehensive Tooth-Level Structure-Language
  Consistency in Dental Radiology}.
\newblock \emph{arXiv preprint arXiv:2607.27378}, 2026.

\bibitem[Liu et~al.(2021)Liu, Zhan, Xu, Ma, Yang, and Wu]{Liu2021}
Bo Liu, Li-Ming Zhan, Li Xu, Lin Ma, Yan Yang, and Xiao-Ming Wu.
\newblock {Slake: A Semantically-Labeled Knowledge-Enhanced Dataset For Medical
  Visual Question Answering}.
\newblock In \emph{{2021 IEEE 18th International Symposium on Biomedical
  Imaging (ISBI)}}, 2021.

\bibitem[Liu et~al.(2025)Liu, Zou, Zhan, Lu, Dong, Chen, Xie, Cao, Wu, and
  Fu]{liu2025gemex}
Bo Liu, Ke Zou, Li-Ming Zhan, Zexin Lu, Xiaoyu Dong, Yidi Chen, Chengqiang Xie,
  Jiannong Cao, Xiao-Ming Wu, and Huazhu Fu.
\newblock {GEMeX: A Large-Scale, Groundable, and Explainable Medical VQA
  Benchmark for Chest X-Ray Diagnosis}.
\newblock In \emph{{2025 IEEE/CVF International Conference on Computer Vision
  (ICCV)}}, 2025.

\bibitem[Liu et~al.(2023)Liu, Li, Wu, and Lee]{Liu2023llava1}
Haotian Liu, Chunyuan Li, Qingyang Wu, and Yong~Jae Lee.
\newblock {Visual Instruction Tuning}.
\newblock In \emph{{Advances in Neural Information Processing Systems}}, 2023.

\bibitem[Liu et~al.(2024{\natexlab{a}})Liu, Li, Li, and Lee]{Liu2024llava15}
Haotian Liu, Chunyuan Li, Yuheng Li, and Yong~Jae Lee.
\newblock {Improved Baselines with Visual Instruction Tuning}.
\newblock In \emph{{2024 IEEE/CVF Conference on Computer Vision and Pattern
  Recognition (CVPR)}}, 2024{\natexlab{a}}.

\bibitem[Liu et~al.(2024{\natexlab{b}})Liu, Duan, Zhang, Li, Zhang, Zhao, Yuan,
  Wang, He, Liu, Chen, and Lin]{Liu2024mmbench}
Yuan Liu, Haodong Duan, Yuanhan Zhang, Bo Li, Songyang Zhang, Wangbo Zhao, Yike
  Yuan, Jiaqi Wang, Conghui He, Ziwei Liu, Kai Chen, and Dahua Lin.
\newblock {MMBench: Is Your Multi-modal Model an All-Around Player?}
\newblock In \emph{{Computer Vision -- ECCV 2024}}, 2024{\natexlab{b}}.

\bibitem[Lumetti et~al.(2024{\natexlab{a}})Lumetti, Pipoli, Bolelli, Ficarra,
  and Grana]{Lumetti2024access}
Luca Lumetti, Vittorio Pipoli, Federico Bolelli, Elisa Ficarra, and Costantino
  Grana.
\newblock {Enhancing Patch-Based Learning for the Segmentation of the
  Mandibular Canal}.
\newblock \emph{{IEEE Access}}, 12, 2024{\natexlab{a}}.

\bibitem[Lumetti et~al.(2024{\natexlab{b}})Lumetti, Pipoli, Bolelli, Ficarra,
  and Grana]{Lumetti2024icpr}
Luca Lumetti, Vittorio Pipoli, Federico Bolelli, Elisa Ficarra, and Costantino
  Grana.
\newblock {Location Matters: Harnessing Spatial Information to Enhance the
  Segmentation of the Inferior Alveolar Canal in CBCTs}.
\newblock In \emph{{International Conference on Pattern Recognition}},
  2024{\natexlab{b}}.

\bibitem[Lumetti et~al.(2026{\natexlab{a}})Lumetti, Di~Bartolomeo, Pellacani,
  Anesi, Grana, and Bolelli]{ToothFairy4}
Luca Lumetti, Mattia Di~Bartolomeo, Arrigo Pellacani, Alexandre Anesi,
  Costantino Grana, and Federico Bolelli.
\newblock {Ontology-Grounded Structured Prediction for Dental CBCT Reporting}.
\newblock In \emph{{Medical Image Computing and Computer Assisted Intervention
  -- MICCAI 2026}}, 2026{\natexlab{a}}.

\bibitem[Lumetti et~al.(2026{\natexlab{b}})Lumetti, Rizzo, Cremonini,
  Candeloro, Lombardo, Grana, and Bolelli]{Bites2Text}
Luca Lumetti, Federico Rizzo, Francesca Cremonini, Ettore Candeloro, Luca
  Lombardo, Costantino Grana, and Federico Bolelli.
\newblock {Do Multimodal LLMs Understand Intraoral Dental Data? Dataset,
  Platform, and Baselines}.
\newblock In \emph{{Computer Vision -- ECCV 2026}}, 2026{\natexlab{b}}.

\bibitem[Lumetti et~al.(2026{\natexlab{c}})Lumetti, Tan, Borghi, van
  Nistelrooij, Rosati, Addison, Li, Vinayahalingam, Grana, and
  Bolelli]{ToothFairy3}
Luca Lumetti, Zhi~Qin Tan, Lorenzo Borghi, Niels van Nistelrooij, Gabriele
  Rosati, Owen Addison, Yunpeng Li, Shankeeth Vinayahalingam, Costantino Grana,
  and Federico Bolelli.
\newblock {ToothFairy3: Scaling CBCT Maxillofacial Segmentation to 77 Classes
  with U-Mamba2}.
\newblock In \emph{{Medical Image Computing and Computer Assisted Intervention
  -- MICCAI 2026}}, 2026{\natexlab{c}}.

\bibitem[Marchesini et~al.(2026)Marchesini, Carpentiero, Del~Gaudio, Farioli,
  Cucchiara, Grana, Cuculo, and Bolelli]{Marchesini2026reportx}
Kevin Marchesini, Omar Carpentiero, Livia Del~Gaudio, Francesco Farioli, Rita
  Cucchiara, Costantino Grana, Vittorio Cuculo, and Federico Bolelli.
\newblock {ReportX: The BraTS Clinical Report Dataset}.
\newblock In \emph{{Medical Image Computing and Computer Assisted Intervention
  -- MICCAI 2026}}, 2026.

\bibitem[Meng et~al.(2026)Meng, Hao, Dai, Feng, Liu, Feng, Wu, Gai, Zhu, Hu,
  Wu, Xu, Li, Xiao, Liu, Zhou, Zhu, Zhao, Fang, Xia, Sun, Wu, and
  Liu]{DentVLM2026}
Zijie Meng, Jin Hao, Xiwei Dai, Yang Feng, Jiaxiang Liu, Bin Feng, Huikai Wu,
  Xiaotang Gai, Hengchuan Zhu, Tianxiang Hu, Yangyang Wu, Hongxia Xu, Jin Li,
  Jun Xiao, Xiaoqiang Liu, Joey~Tianyi Zhou, Fudong Zhu, Zhihe Zhao, Bing Fang,
  Lunguo Xia, Jimeng Sun, Jian Wu, and Zuozhu Liu.
\newblock {A multimodal vision-language model for comprehensive dental
  diagnosis and enhanced clinical practice}.
\newblock \emph{{Nature Communications}}, 17, 2026.

\bibitem[Moor et~al.(2023)Moor, Huang, Wu, Yasunaga, Dalmia, Leskovec, Zakka,
  Reis, and Rajpurkar]{Moor2023}
Michael Moor, Qian Huang, Shirley Wu, Michihiro Yasunaga, Yash Dalmia, Jure
  Leskovec, Cyril Zakka, Eduardo~Pontes Reis, and Pranav Rajpurkar.
\newblock {Med-Flamingo: a Multimodal Medical Few-shot Learner}.
\newblock In \emph{{Proceedings of the 3rd Machine Learning for Health
  Symposium}}, 2023.

\bibitem[Ostmeier et~al.(2024)Ostmeier, Xu, Chen, Varma, Blankemeier,
  Bluethgen, Michalson, Moseley, Langlotz, Chaudhari, and Delbrouck]{GREEN}
Sophie Ostmeier, Justin Xu, Zhihong Chen, Maya Varma, Louis Blankemeier,
  Christian Bluethgen, Arne~Edward Michalson, Michael Moseley, Curtis Langlotz,
  Akshay~S. Chaudhari, and Jean-Benoit Delbrouck.
\newblock {GREEN: Generative Radiology Report Evaluation and Error Notation}.
\newblock In \emph{{Findings of the Association for Computational Linguistics:
  EMNLP 2024}}, 2024.

\bibitem[Radford et~al.(2021)Radford, Kim, Hallacy, Ramesh, Goh, Agarwal,
  Sastry, Askell, Mishkin, Clark, Krueger, and Sutskever]{radford2021clip}
Alec Radford, Jong~Wook Kim, Chris Hallacy, Aditya Ramesh, Gabriel Goh,
  Sandhini Agarwal, Girish Sastry, Amanda Askell, Pamela Mishkin, Jack Clark,
  Gretchen Krueger, and Ilya Sutskever.
\newblock {Learning Transferable Visual Models From Natural Language
  Supervision}.
\newblock In \emph{Proceedings of the 38th International Conference on Machine
  Learning}, 2021.

\bibitem[Sellergren et~al.(2026)Sellergren, Kazemzadeh, Mahvar, Kiraly,
  Traverse, Kohlberger, Gao, Jaroensri, Xu, Jamil, et~al.]{Sellergren2025}
Andrew Sellergren, Sahar Kazemzadeh, Fereshteh Mahvar, Atilla Kiraly, Madeleine
  Traverse, Timo Kohlberger, Chufan Gao, Ronnachai Jaroensri, Shawn Xu, Fayaz
  Jamil, et~al.
\newblock {An open vision-language model for diverse medical applications}.
\newblock \emph{{Nature Medicine}}, 32, 2026.

\bibitem[Shi et~al.(2025)Shi, Zhu, Wang, Hu, Guo, Li, and Wu]{shi2025Med-2e3}
Yiming Shi, Xun Zhu, Kaiwen Wang, Ying Hu, Chenyi Guo, Miao Li, and Ji Wu.
\newblock {Med-2E3: A 2D-Enhanced 3D Medical Multimodal Large Language Model}.
\newblock In \emph{{2025 IEEE International Conference on Bioinformatics and
  Biomedicine (BIBM)}}, 2025.

\bibitem[Tran et~al.(2025)Tran, Tran, Hauswirth, and Le~Phuoc]{Tran2025}
Duong~T. Tran, Trung-Kien Tran, Manfred Hauswirth, and Danh Le~Phuoc.
\newblock {ReasonVQA: A Multi-Hop Reasoning Benchmark with Structural Knowledge
  for Visual Question Answering}.
\newblock In \emph{{2025 IEEE/CVF International Conference on Computer Vision
  (ICCV)}}, 2025.

\bibitem[van Nistelrooij et~al.(2026)van Nistelrooij, Kr{\"a}mer, Kempers,
  Beyer, Bolelli, Xi, Berg{\'e}, Heiland, Maier-Hein, Vinayahalingam, and
  Isensee]{vanNistelrooij2026toothseg}
Niels van Nistelrooij, Lars Kr{\"a}mer, Steven Kempers, Michel Beyer, Federico
  Bolelli, Tong Xi, Stefaan Berg{\'e}, Max Heiland, Klaus~H. Maier-Hein,
  Shankeeth Vinayahalingam, and Fabian Isensee.
\newblock {ToothSeg: Robust Tooth Instance Segmentation and Numbering in CBCT
  Using Deep Learning and Self-Correction}.
\newblock \emph{{IEEE Journal of Biomedical and Health Informatics}}, 30, 2026.

\bibitem[Veronese et~al.(2026)Veronese, Lugli, Carpentiero, Marchesini,
  Lumetti, and Bolelli]{Veronese2026registration}
Alex Veronese, Matteo Lugli, Omar Carpentiero, Kevin Marchesini, Luca Lumetti,
  and Federico Bolelli.
\newblock {Landmark-Guided Coarse-to-Fine Registration of Intraoral Scans and
  Cone-Beam CT}.
\newblock In \emph{{Medical Image Computing and Computer Assisted Intervention
  -- MICCAI 2026 Satellite Events}}, 2026.

\bibitem[{W3C RDF Data Shapes Working Group}(2017)]{w3c_shacl_2017}
{W3C RDF Data Shapes Working Group}.
\newblock {Shapes Constraint Language (SHACL)}.
\newblock {W3C Recommendation}, World Wide Web Consortium (W3C), 2017.

\bibitem[Wang et~al.(2026)Wang, Li, Wu, Liu, Zhang, Ni, Luo, Chen, Zhang, Liu,
  et~al.]{wang2026sts}
Yaqi Wang, Zhi Li, Chengyu Wu, Jun Liu, Yifan Zhang, Jiaxue Ni, Qian Luo,
  Jialuo Chen, Hongyuan Zhang, Jin Liu, et~al.
\newblock {MICCAI STS 2024 challenge: Semi-supervised instance-level tooth
  segmentation in panoramic X-ray and CBCT images}.
\newblock \emph{Medical Image Analysis}, 110, 2026.

\bibitem[Wu et~al.(2025)Wu, Zhang, Zhang, Hui, Wang, and Xie]{Wu2025radfm}
Chaoyi Wu, Xiaoman Zhang, Ya Zhang, Hui Hui, Yanfeng Wang, and Weidi Xie.
\newblock {Towards generalist foundation model for radiology by leveraging
  web-scale 2D\&3D medical data}.
\newblock \emph{{Nature Communications}}, 16, 2025.

\bibitem[Xin et~al.(2026)Xin, Ates, Gong, and Shao]{Xin2025med3dvlm}
Yu Xin, Gorkem~Can Ates, Kuang Gong, and Wei Shao.
\newblock {Med3DVLM: An Efficient Vision-Language Model for 3D Medical Image
  Analysis}.
\newblock \emph{{IEEE Journal of Biomedical and Health Informatics}}, 30, 2026.

\bibitem[Xiong et~al.(2026)Xiong, Meng, Hu, Zhou, Feng, and
  Liu]{Xiong2026IOSVLM}
Huimin Xiong, Zijie Meng, Tianxiang Hu, Chenyi Zhou, Yang Feng, and Zuozhu Liu.
\newblock {IOSVLM: A 3D Vision-Language Model for Unified Dental Diagnosis from
  Intraoral Scans}.
\newblock In \emph{{Medical Image Computing and Computer Assisted Intervention
  -- MICCAI 2026}}, 2026.

\bibitem[Yan et~al.(2024)Yan, Yuan, Du, Liao, Guo, Cui, and Li]{Yan2023CLEVR3D}
Xu Yan, Zhihao Yuan, Yuhao Du, Yinghong Liao, Yao Guo, Shuguang Cui, and Zhen
  Li.
\newblock {Comprehensive Visual Question Answering on Point Clouds through
  Compositional Scene Manipulation}.
\newblock \emph{{IEEE Transactions on Visualization and Computer Graphics}},
  30, 2024.

\bibitem[Yu et~al.(2023)Yu, Endo, Krishnan, Pan, Tsai, Reis, Fonseca, Lee,
  Abad, Ng, et~al.]{yu2023evaluating}
Feiyang Yu, Mark Endo, Rayan Krishnan, Ian Pan, Andy Tsai, Eduardo~Pontes Reis,
  Eduardo Kaiser Ururahy~Nunes Fonseca, Henrique Min~Ho Lee, Zahra
  Shakeri~Hossein Abad, Andrew~Y. Ng, et~al.
\newblock {Evaluating progress in automatic chest X-ray radiology report
  generation}.
\newblock \emph{Patterns}, 4, 2023.

\bibitem[Yue et~al.(2024)Yue, Ni, Zhang, Zheng, Liu, Zhang, Stevens, Jiang,
  Ren, Sun, et~al.]{yue2024mmmu}
Xiang Yue, Yuansheng Ni, Kai Zhang, Tianyu Zheng, Ruoqi Liu, Ge Zhang, Samuel
  Stevens, Dongfu Jiang, Weiming Ren, Yuxuan Sun, et~al.
\newblock {MMMU: A Massive Multi-Discipline Multimodal Understanding and
  Reasoning Benchmark for Expert AGI}.
\newblock In \emph{{2024 IEEE/CVF Conference on Computer Vision and Pattern
  Recognition (CVPR)}}, 2024.

\bibitem[Zelelew et~al.(2026)Zelelew, Borghi, Marchesini, Lugli, Grana, and
  Bolelli]{Zelelew2026iop}
Yibeltal~Assefa Zelelew, Lorenzo Borghi, Kevin Marchesini, Matteo Lugli,
  Costantino Grana, and Federico Bolelli.
\newblock {A Public Dataset for Tooth Segmentation in Multi-View Intraoral
  Photographs}.
\newblock In \emph{{Medical Image Computing and Computer Assisted Intervention
  -- MICCAI 2026 Satellite Events}}, 2026.

\bibitem[Zhang et~al.(2024)Zhang, Wu, Zhao, Lin, Zhang, Wang, and
  Xie]{Zhang2023}
Xiaoman Zhang, Chaoyi Wu, Ziheng Zhao, Weixiong Lin, Ya Zhang, Yanfeng Wang,
  and Weidi Xie.
\newblock {Development of a large-scale medical visual question-answering
  dataset}.
\newblock \emph{{Communications Medicine}}, 4, 2024.

\bibitem[Zhang et~al.(2025)Zhang, Wu, Zhao, Lei, Tian, Zhang, Xie, and
  Wang]{zhang2025RadGenome-Chest}
Xiaoman Zhang, Chaoyi Wu, Ziheng Zhao, Jiayu Lei, Weiwei Tian, Ya Zhang, Weidi
  Xie, and Yanfeng Wang.
\newblock {Development of a large-scale grounded vision language dataset for
  chest CT analysis}.
\newblock \emph{Scientific Data}, 12, 2025.

\bibitem[Zhong et~al.(2025)Zhong, Wang, Wu, Hsu, Somasundaram, Bi, Kulkarni,
  Ma, Collins, Baird, Ahn, Feng, Kamel, Lin, Greineder, Atalay, Jiao, and
  Bai]{CTPA2025}
Zhusi Zhong, Yuli Wang, Jing Wu, Wen-Chi Hsu, Vin Somasundaram, Lulu Bi,
  Shreyas Kulkarni, Zhuoqi Ma, Scott Collins, Grayson Baird, Sun~Ho Ahn, Xue
  Feng, Ihab Kamel, Cheng~Ting Lin, Colin Greineder, Michael Atalay, Zhicheng
  Jiao, and Harrison Bai.
\newblock {Vision-language model for report generation and outcome prediction
  in CT pulmonary angiogram}.
\newblock \emph{{npj Digital Medicine}}, 8, 2025.

\end{thebibliography}


\begin{thebibliography}{8}
\providecommand{\natexlab}[1]{#1}
\providecommand{\url}[1]{\texttt{#1}}
\expandafter\ifx\csname urlstyle\endcsname\relax
  \providecommand{\doi}[1]{doi: #1}\else
  \providecommand{\doi}{doi: \begingroup \urlstyle{rm}\Url}\fi

\bibitem[Banerjee and Lavie(2005)]{banerjee2005meteor}
Satanjeev Banerjee and Alon Lavie.
\newblock {METEOR: An Automatic Metric for MT Evaluation with Improved
  Correlation with Human Judgments}.
\newblock In \emph{{Proceedings of the ACL Workshop on Intrinsic and Extrinsic
  Evaluation Measures for Machine Translation and/or Summarization}}, 2005.

\bibitem[{International Organization for Standardization}(2016)]{iso3950_supp}
{International Organization for Standardization}.
\newblock {ISO} 3950:2016 {Dentistry} -- {Designation} system for teeth and
  areas of the oral cavity.
\newblock International Standard, 2016.

\bibitem[Jain et~al.(2021)Jain, Agrawal, Saporta, Truong, Duong, Bui, Chambon,
  Zhang, Lungren, Ng, Langlotz, and Rajpurkar]{jain2021radgraph}
Saahil Jain, Ashwin Agrawal, Adriel Saporta, Steven Truong, Du~Nguyen Duong,
  Tan Bui, Pierre Chambon, Yuhao Zhang, Matthew~P. Lungren, Andrew~Y. Ng,
  Curtis~P. Langlotz, and Pranav Rajpurkar.
\newblock {RadGraph: Extracting Clinical Entities and Relations from Radiology
  Reports}.
\newblock In \emph{{Proceedings of the Neural Information Processing Systems
  Track on Datasets and Benchmarks}}, 2021.

\bibitem[Lee et~al.(2020)Lee, Yoon, Kim, Kim, Kim, So, and
  Kang]{lee2020biobert}
Jinhyuk Lee, Wonjin Yoon, Sungdong Kim, Donghyeon Kim, Sunkyu Kim, Chan~Ho So,
  and Jaewoo Kang.
\newblock {BioBERT: a pre-trained biomedical language representation model for
  biomedical text mining}.
\newblock \emph{{Bioinformatics}}, 36, 2020.

\bibitem[Lin(2004)]{lin2004rouge}
Chin-Yew Lin.
\newblock {ROUGE: A Package for Automatic Evaluation of Summaries}.
\newblock In \emph{{Text Summarization Branches Out}}, 2004.

\bibitem[Papineni et~al.(2002)Papineni, Roukos, Ward, and
  Zhu]{papineni2002bleu}
Kishore Papineni, Salim Roukos, Todd Ward, and Wei-Jing Zhu.
\newblock {BLEU: A Method for Automatic Evaluation of Machine Translation}.
\newblock In \emph{{Proceedings of the 40th Annual Meeting of the Association
  for Computational Linguistics}}, 2002.

\bibitem[Zhang et~al.(2020)Zhang, Kishore, Wu, Weinberger, and
  Artzi]{zhang2020bertscore}
Tianyi Zhang, Varsha Kishore, Felix Wu, Kilian~Q. Weinberger, and Yoav Artzi.
\newblock {BERTScore: Evaluating Text Generation with BERT}.
\newblock In \emph{{International Conference on Learning Representations}},
  2020.

\bibitem[Zhao et~al.(2024)Zhao, Wu, Zhang, Zhang, Wang, and
  Xie]{zhao2024ratescore}
Weike Zhao, Chaoyi Wu, Xiaoman Zhang, Ya Zhang, Yanfeng Wang, and Weidi Xie.
\newblock {RaTEScore: A Metric for Radiology Report Generation}.
\newblock In \emph{{Proceedings of the 2024 Conference on Empirical Methods in
  Natural Language Processing}}, 2024.

\end{thebibliography}
}

\clearpage



\clearpage
\iftoggle{cvprfinal}{}{\setcounter{page}{1}}
\maketitlesupplementary

%



\section{Ontology and Patient Knowledge Graphs}
\label{supp:graphs}

This section describes the ontology that serves as the schema of the ToothFairy-VQA patient graphs (\cref{sec:patient_graphs} of the main paper), the SHACL rules that validate them, and an example patient graph. Namespace IRIs are abbreviated: \texttt{tf:} denotes the ontology namespace and \texttt{case:} the namespace of one patient graph.

\smallskip\noindent\textbf{Design principles.}
The ontology is built around a few choices that let heterogeneous sources describe the same patient.
\emph{(i) One graph per patient, one node per structure.} Each patient graph contains all 32 permanent tooth slots, present or not, together with jawbones, canals and sinuses; every source attaches its findings to these shared nodes, so a finding on tooth 36 from the segmentation mask and one from a radiological report meet on the same node. FDI (ISO 3950) numbering, used by both mask labels and reports, acts as the join key.
\emph{(ii) Source-independent classes with explicit provenance.} A crown is a \texttt{tf:Crown} whether a mask or a report describes it; only its provenance (\texttt{tf:fromSource}) differs. Report findings also keep the sentence they were read from as evidence.
\emph{(iii) Agreements are merged, disagreements are kept.} Findings that agree are merged into one node with all their sources; findings that disagree stay separate and are flagged by SHACL for review.
\emph{(iv) OWL describes, SHACL checks.} OWL defines the vocabulary under the open-world assumption, while closed-world requirements (\eg, ``a tooth has exactly one FDI number'') and cross-source consistency checks are expressed as SHACL shapes.
Overall, the ontology contains 47 classes, 11 object properties, 33 attribute properties and 51 SHACL node shapes. Every term carries a label and a clinical definition, including the report wordings it covers.

\begin{figure}[t]
\begin{lstlisting}[style=tfplain]
Patient
Modality              CBCT | IOP* | IOS*
Metadata
Source                SegmentationMask | TextReport
Finding
|-- SegmentedStructure, ToothCanalDistance  (mask)
|-- ToothAbsence
|   \-- PostExtractionSocket
|-- RootResidue
|-- Restoration
|   |-- ProstheticDevice
|   |     Crown | Bridge | PostAndCore |
|   |     RemovableProsthesis | HealingAbutment
|   \-- Implant | Filling | EndodonticTreatment
|-- OrthodonticAppliance
|-- Caries | PeriapicalLesion | PathologicalLesion
|-- SinusPathology | JawAtrophy
|-- ToothDevelopmentPathology
\-- MandibularCanalCourse | MandibularCondyleFinding
AnatomicalStructure
      Tooth | Pulp | Jawbone | AlveolarCanal |
      IncisiveCanal | LingualCanal |
      MaxillarySinus | MandibularCondyle
StructurePosition
      ToothPosition | SidePosition | JawPosition
\end{lstlisting}
\caption{Class hierarchy (47 classes). Siblings are separated by \texttt{|}; * marks classes reserved for future modalities.}
\label{fig:class_hierarchy}
\end{figure}

\smallskip\noindent\textbf{Classes and relations.}
\cref{fig:class_hierarchy} shows the class hierarchy. Six top-level classes form a chain: a \texttt{Patient} has acquisitions (\texttt{Modality}), each annotated by one or more \texttt{Source}s, from which \texttt{Finding}s are read; findings are about \texttt{AnatomicalStructure}s, which have a \texttt{StructurePosition}. The object properties (\cref{tab:relations}) mirror this chain. Findings that involve several teeth in different roles use two sub-properties of \texttt{aboutStructure}: \texttt{supportTooth} for a tooth carrying a restoration (\eg, a bridge abutment) and \texttt{replacesTooth} for the slot of a missing tooth (\eg, an implant or pontic). A separate relation, \texttt{relatedTooth}, marks teeth used only as landmarks (\eg, the tooth a canal runs near), which are not themselves described by the finding.

\begin{table}[t]
    \centering
    \footnotesize
    \caption{Object properties of the ontology.}
    \label{tab:relations}
    \rowcolors{2}{cyan!10}{white}
    \begin{tabular}{l l}
        \rowcolor{white}
        \toprule
        Property & Domain $\rightarrow$ Range \\
        \midrule
        \texttt{hasModality} & Patient $\rightarrow$ Modality \\
        \texttt{hasStructure} & Patient $\rightarrow$ AnatomicalStructure \\
        \texttt{hasMetadata} & Modality $\rightarrow$ Metadata \\
        \texttt{ofModality} & Source $\rightarrow$ Modality \\
        \texttt{fromSource} & Finding $\rightarrow$ Source \\
        \texttt{aboutStructure} & Finding $\rightarrow$ AnatomicalStructure \\
        \quad\texttt{supportTooth} & Finding $\rightarrow$ Tooth \\
        \quad\texttt{replacesTooth} & Finding $\rightarrow$ Tooth \\
        \texttt{relatedTooth} & Finding $\rightarrow$ Tooth \\
        \texttt{aboutImplant} & Crown $\rightarrow$ Implant \\
        \texttt{hasPosition} & AnatomicalStructure $\rightarrow$ StructurePosition \\
        \bottomrule
    \end{tabular}
\end{table}

\smallskip\noindent\textbf{Attribute properties.}
The 33 attribute properties fall into four groups (\cref{tab:attributes}). Acquisition properties store voxel spacing and orientation; geometric properties (bounding box, centroid, volume, tooth--canal distance) are computed from the segmentation mask; position properties give FDI number, side and jaw; and finding qualifiers encode the clinical descriptors found in the reports. Qualifiers take values from closed vocabularies enforced by SHACL, to which free report wording is normalized (\eg, ``vestibular'' $\rightarrow$ \texttt{buccal}).

\begin{table}[t]
    \centering
    \footnotesize
    \caption{Attribute properties, grouped by purpose, with examples.}
    \rowcolors{2}{cyan!10}{white}
    \label{tab:attributes}
    \begin{tabularx}{\columnwidth}{l Y}
    \rowcolor{white}
        \toprule
        Group & Examples \\
        \midrule
        Acquisition & \texttt{spacing}, \texttt{orientationMatrix} \\
        Geometry (mask) & \texttt{boundingBox}, \texttt{centroid}, \texttt{volume}, \texttt{distance} \\
        Position & \texttt{fdiNumber}, \texttt{side}, \texttt{jaw} \\
        Qualifiers (reports) & \texttt{treatmentQuality} (adequate, underfilled, \dots), \texttt{severity}, \texttt{radiodensity}, \texttt{lesionKind}, \texttt{eruptionStatus}, \texttt{toothOrientation}, \texttt{canalPosition}, \texttt{cawoodHowellClass}, \dots \\
        \bottomrule
    \end{tabularx}
\end{table}

\smallskip\noindent\textbf{Findings.}
\cref{tab:findings} groups the finding classes by type. Each finding is linked to at least one source and to the structures it is about, with SHACL enforcing the expected structure type (\eg, a filling is about exactly one tooth, a sinus pathology about one maxillary sinus). Findings on several teeth are split per tooth when the class refers to a single tooth, whereas bridges, dentures and orthodontic appliances remain single objects linked to all their teeth. The two sources are complementary: the segmentation mask provides geometry for every segmented structure and for crowns, bridges and implants, while the reports provide what the mask cannot show, such as fillings, endodontic treatments, caries, lesions and canal descriptions, together with their clinical qualifiers. Absences and prosthetic restorations can come from both, and are reconciled during the merge (\cref{subsec:graph}).

\begin{table}[t]
    \centering
    \footnotesize
    \setlength{\tabcolsep}{4pt}
    \caption{Finding classes grouped by type, with their sources and number of instances in the 622 patient graphs.}
    \label{tab:findings}
    \rowcolors{2}{cyan!10}{white}
    \begin{tabularx}{\columnwidth}{Y l r}
        \toprule
        \rowcolor{white}
        Group (classes) & Source & Instances \\
        \midrule
        \textit{Mask geometry}: SegmentedStructure, ToothCanalDistance & mask & 29,535 \\
        \textit{Absences}: ToothAbsence, PostExtractionSocket, RootResidue & both & 3,276 \\
        \textit{Prostheses}: Crown, Bridge, Implant & both & 1,587 \\
        \textit{Other restorations}: Filling, EndodonticTreatment, PostAndCore, RemovableProsthesis, HealingAbutment, OrthodonticAppliance & reports & 2,299 \\
        \textit{Pathologies}: Caries, PeriapicalLesion, PathologicalLesion, SinusPathology, JawAtrophy, ToothDevelopmentPathology & reports & 2,337 \\
        \textit{Anatomical descriptions}: MandibularCanalCourse, MandibularCondyleFinding & reports & 1,537 \\
        \bottomrule
    \end{tabularx}
\end{table}

\smallskip\noindent\textbf{Anatomy and validation.}
Anatomical structures (teeth, pulps, jawbones, alveolar, incisive and lingual canals, maxillary sinuses and mandibular condyles) are linked to a position node giving FDI number, side and jaw as applicable. Tooth slots always exist, so a missing tooth is stated explicitly by a \texttt{ToothAbsence} finding rather than by a missing node.
The 51 SHACL shapes fall into three groups. \emph{Constraints} (34 shapes) check the form of the graph: cardinalities, datatypes, value sets, agreement between FDI quadrant and side/jaw, uniqueness of structures per patient, and the structure type each finding refers to. \emph{Warning rules} (13 shapes) flag contradictions that a clinician must settle, such as two sources describing the same restoration differently, a tooth reported as absent but segmented in the mask, a natural-tooth finding on an implant slot, or a lesion whose morphology contradicts its density; findings flagged by a warning are excluded from question generation (\cref{sec:answers} of the main paper). \emph{Info rules} (4 shapes) report situations that may be correct but deserve inspection, \eg, two reports judging the same endodontic treatment differently.
\begin{table}[t]
    \centering
    \footnotesize
    \caption{Statistics of the 622 patient graphs.}
    \label{tab:corpus_stats}
    \rowcolors{2}{cyan!10}{white}
    \begin{tabularx}{\columnwidth}{l Y}
        \toprule
        Sources & 527 segmentation masks, 1,000 radiological reports \\
        Size & 734 triples and 162 nodes per graph on average \\
        Findings & 40,571: 29,995 mask only, 9,446 reports only, 1,130 both \\
        Evidence & 14,210 report sentences \\
        \midrule
        \rowcolor{white}
        \multicolumn{2}{@{}l}{\textit{Findings describable by both sources} (mask / reports / both)} \\
        Crown & 330 / 475 / 185 \\
        Implant & 53 / 174 / 106 \\
        Bridge & 77 / 113 / 74 \\
        ToothAbsence & -- / 2,238 / 765 \\
        \bottomrule
    \end{tabularx}
\end{table}
\subsection{Ontology Graph Visualization}
\label{supp:ontology_vis}


An interactive, browser-based 3D viewer\iftoggle{cvprfinal}{\footnote{\label{fn:viewer}\url{https://ditto.ing.unimore.it/toothfairyvqa/}}}{} provides an \emph{ontology view} and a \emph{case view} for patient graphs (\cref{supp:patient_graph_vis}), both of which let users select a node to open a panel showing its label, definition, attributes, and relations.

In the ontology view, every class and property is a node whose shape encodes its kind (classes, object properties and attribute properties), and links represent subclass, domain and range relations. Selecting a term highlights its neighborhood and shows its definition, subclasses and the properties it participates in.

\smallskip\noindent\textbf{Video S1\iftoggle{cvprfinal}{\footref{fn:viewer}}{}.}
The video shows the ontology view: after a rotation around the graph, the six top-level classes are selected in turn, following the chain \texttt{Patient} $\rightarrow$ \texttt{Modality} $\rightarrow$ \texttt{Source} $\rightarrow$ \texttt{Finding} $\rightarrow$ \texttt{AnatomicalStructure} $\rightarrow$ \texttt{StructurePosition}.

\begin{figure*}[t]
\begin{lstlisting}[style=tfturtle]
case:tooth41 a tf:Tooth ; tf:hasPosition case:position41 .
case:position41 a tf:ToothPosition ; tf:fdiNumber 41 ; tf:side "right" ; tf:jaw "lower" .

# Geometry from the mask
case:tooth41Segment a tf:SegmentedStructure ; tf:aboutStructure case:tooth41 ; tf:fromSource case:mask ;
    tf:boundingBox "194 331 100 211 371 156" ; tf:volume 255.771 .
case:canalDistance41 a tf:ToothCanalDistance ; tf:aboutStructure case:tooth41, case:alveolarCanalRight ;
    tf:fromSource case:mask ; tf:distance 22.17 .

# Two reports agree: one finding, two sources, both sentences kept as evidence
case:endodonticTreatment1 a tf:EndodonticTreatment ; tf:aboutStructure case:tooth41 ;
    tf:fromSource case:report1, case:report2 ; tf:treatmentQuality "adequate" ;
    rdfs:comment "Tooth 41 endodontically treated.",
        "Endodontic treatment of tooth 41, adequate, with endodontic material extending beyond the root apex." .

# Mask and report agree: one implant with mask geometry
case:implant3 a tf:Implant ; tf:replacesTooth case:tooth45 ; tf:fromSource case:mask, case:report2 ;
    tf:centroid "147.6 291.8 104.7" ; rdfs:comment "Endosseous implants in positions 45-46-47." .

# Absence implied by the reports and confirmed by the mask
case:toothAbsence14 a tf:ToothAbsence ; tf:aboutStructure case:tooth14 ;
    tf:fromSource case:mask, case:report1, case:report2 ;
    rdfs:comment "... in the presence of near-total edentulism of the 3rd quadrant." .
\end{lstlisting}
\caption{Excerpt of a patient graph (Turtle) built from one segmentation mask and two radiological reports.}
\label{fig:turtle_excerpt}
\end{figure*}

\subsection{Example Patient Knowledge Graph}
\label{supp:patient_graph_vis}

In the case view, a patient graph is laid out anatomically: each segmented structure and restoration is placed at its centroid in the scan, and report findings are placed next to the structures they refer to. The graph therefore takes the shape of the mouth, and findings from the mask and from the reports gather on the same tooth, canal, sinus and jawbone nodes. A dental chart above the 3D view summarizes, for each FDI slot, whether the tooth is segmented and which findings involve it, and SHACL flags are highlighted directly on the affected nodes. Selecting a finding shows its teeth, geometry, attributes, sources and the report sentences it was read from.

\smallskip\noindent\textbf{Video S2\iftoggle{cvprfinal}{\footref{fn:viewer}}{}.}
The video shows three patient graphs in the case view. For each, a few findings are selected to illustrate how the sources combine, \eg, an implant segmented in the mask and described in both reports, merged into a single finding with three sources; a bridge supported by two teeth and replacing two others; and a periapical lesion described by both reports.

\smallskip\noindent\textbf{Excerpt of a patient graph.}
\cref{fig:turtle_excerpt} shows an excerpt of a patient graph built from one segmentation mask and two radiological reports of the same CBCT scan. It illustrates the three kinds of agreement the graph records: two reports describing the same endodontic treatment, a mask and a report describing the same implant, and an absence implied by the reports and confirmed by the mask. It also shows how report wording is normalized: a treatment described as ``adequate, with endodontic material extending beyond the root apex'' is typed \texttt{adequate}.

\smallskip\noindent\textbf{Corpus statistics and queries.}
\cref{tab:corpus_stats} summarizes the 622 patient graphs. Most findings come from a single source, as the mask and the reports largely describe different aspects of the patient; where both can describe the same finding (absences and prosthetic restorations), a substantial share is confirmed by both. Answers to the questions are computed by SPARQL queries over these graphs (\cref{sec:answers} of the main paper).

\section{ToothFairy-VQA Dataset Details}
\label{supp:dataset}

\subsection{Question Taxonomy}
\label{supp:taxonomy}

\smallskip\noindent\textbf{Question schemas.}
A question schema is a parameterized query over the patient graph (\cref{sec:taxonomy} of the main paper). Each schema defines a parameterized question-generation procedure, specifying its family, tier, answer type, negative-answer policy (\cref{supp:negatives}), and parameters. It also defines a sequence of graph operations, ending in \eg, \emph{verify}, \emph{query}, \emph{count}, \emph{compare}, \emph{locate}, or \emph{identify}, which is compiled into SPARQL and evaluated on each patient graph. One or more natural-language templates express the resulting questions, while their answers are systematically derived from the graph. \cref{tab:supp_schema_examples} illustrates three of the 80 schemas, covering different families, tiers, and answer types.

\begin{table*}[t]
    \centering
    \footnotesize
    \setlength{\tabcolsep}{3.5pt}
    \caption{Three of the 80 question schemas. The program is a sequence of graph operations compiled into a SPARQL query and evaluated on each patient graph for every valid parameter combination. The examples are test questions shown in their canonical wording.}
    \label{tab:supp_schema_examples}
    \rowcolors{2}{cyan!10}{white}
    \begin{tabularx}{\textwidth}{>{\raggedright\arraybackslash}p{1.45cm} >{\raggedright\arraybackslash}p{1.7cm} >{\raggedright\arraybackslash}p{3.0cm} >{\raggedright\arraybackslash\ttfamily\scriptsize}X >{\raggedright\arraybackslash}p{3.4cm} r}
    \toprule
    \rowcolor{white}
    \textbf{Schema} & \textbf{Answer type, negatives} & \textbf{Template} & \textbf{Program} & \textbf{Example} & \textbf{Train / Test} \\
    \midrule
    \schema{S1.1}\newline F1, T1 & Boolean,\newline explicit
        & Is tooth \{fdi\} \{polarity\}?
        & select(Tooth) filter(fdi) query(status)
        & Is tooth 14 present? $\rightarrow$ \emph{no}
        & 4,864 / 1,066 \\
    \addlinespace
    \schema{S8.6}\newline F8, T4 & FDI-choice set,\newline closed-world
        & Which missing teeth in the \{region\} have been replaced by an implant or a bridge, and by what?
        & select(Tooth) filter(region) filter(status = absent) relate(replacesTooth$^{-1}$) filter(class $\in$ \{Crown, Bridge, Implant\}) query(fdi, class)
        & \dots\ in the lower right quadrant \dots? $\rightarrow$ \emph{46 (crown, implant), 47 (crown, implant)}
        & 196 / 54 \\
    \addlinespace
    \schema{S14.8}\newline F14, T3 & Distance,\newline positive
        & What is the shortest distance between tooth \{fdi\} and the \{side\} mandibular canal, in mm?
        & select(ToothCanalDistance) filter(at = fdi) query(distance)
        & \dots\ tooth 48 and the right mandibular canal \dots? $\rightarrow$ \emph{5.6}
        & 1,995 / 532 \\
    \bottomrule
    \end{tabularx}
\end{table*}

\smallskip\noindent\textbf{Families and tiers.}
Each schema belongs to one of 16 families, grouping questions by clinical subject (\cref{tab:supp_families}), and to one of six tiers, grouping them by the skill required to answer (\cref{tab:supp_tiers}). The two axes are complementary: a family usually spans several tiers (\eg, F1 contains recognition questions, such as ``Is tooth 14 present?'', and relational questions, such as ``Are both teeth 11 and 14 present?''), and a tier spans several families. Families F1--F11 are built mainly on segmentation masks, while F13--F16 cover findings described only in the radiological reports; F12 groups the free-text descriptions.

\begin{table*}[t]
    \centering
    \footnotesize
    \setlength{\tabcolsep}{4pt}
    \caption{The 16 question families. Answer types: Boolean (Bool), choice (Ch), count (Cnt), distance (Dist), FDI set (Set), FDI span set (Span), FDI-choice set (ChSet), 3D box (Box), free text (Free).}
    \label{tab:supp_families}
    \rowcolors{2}{cyan!10}{white}
    \begin{tabularx}{\textwidth}{l l Y l r r r}
    \toprule
    \rowcolor{white}
    & \textbf{Family} & \textbf{Questions about} & \textbf{Answer types} & \textbf{Schemas} & \textbf{Train} & \textbf{Test} \\
    \midrule
    F1  & Tooth presence            & Whether teeth are present or missing; lists and counts per region; logical combinations of two teeth & Bool, Ch, Cnt, Set & 5 & 19,552 & 4,665 \\
    F2  & Tooth type                & Incisors, canines, premolars, molars and third molars present in a region; type of a boxed tooth & Bool, Ch, Cnt & 3 & 15,585 & 3,669 \\
    F3  & Pulp                      & Locating a pulp; the tooth a boxed pulp belongs to; relative pulp size of two teeth & FDI, Ch, Box & 3 & 15,175 & 3,802 \\
    F4  & Other anatomical structures & Locating and identifying jawbones, alveolar, incisive and lingual canals and maxillary sinuses; left--right size comparison & Ch, Box & 3 & 5,768 & 1,412 \\
    F5  & Restoration presence and type & Restorations present in a region; type of the fixed restoration at a tooth or in a box & Bool, Ch & 4 & 8,736 & 2,069 \\
    F6  & Restoration localization  & The teeth, quadrant or jaw of a restoration & Bool, Ch, Set & 4 & 1,308 & 348 \\
    F7  & Counting                  & Number of crowns, bridges and implants in a region & Cnt & 1 & 528 & 137 \\
    F8  & Roles and multi-hop relations & Abutments, pontics and implant-borne crowns; missing teeth replaced or not, and by what & Bool, Ch, Cnt, Set, ChSet & 8 & 1,548 & 405 \\
    F9  & Arch-level reasoning      & Mesial, distal, antagonist and contralateral teeth; edentulous spans; free-end saddles & Bool, Span & 3 & 5,700 & 1,244 \\
    F10 & Geometry and measurement  & Size comparisons with a margin; relative positions; roots in close relationship with the canal & Bool, Ch & 3 & 1,772 & 454 \\
    F11 & Grounding                 & Locating a tooth or a restoration; identifying the tooth or restoration in a box & FDI, Ch, Box & 3 & 17,178 & 4,329 \\
    F12 & Free-text descriptions    & Descriptions of a jaw, a tooth or an anatomical district (\cref{sec:freetext} of the main paper) & Free & 11 & 7,287 & 1,980 \\
    F13 & Treatments and pathologies & Endodontic treatments and their quality, fillings, caries and severity, periapical lesions, root residues, post-extraction sockets, sinus pathology, peri-implant bone loss & Bool, Ch & 12 & 7,859 & 1,929 \\
    F14 & Mandibular canal          & Course of the canal (bucco-lingual position, depth, regularity); tooth--canal proximity and distance & Bool, Ch, Dist & 6 & 3,295 & 819 \\
    F15 & Impacted and developing teeth & Impaction, bone coverage and orientation of a tooth; pattern of bone loss; developmental anomalies & Bool, Ch & 5 & 651 & 220 \\
    F16 & Jawbone atrophy and lesions & Severity, dimension, Cawood--Howell class and location of ridge atrophy; radiodensity and location of bone lesions & Ch, Set & 6 & 601 & 122 \\
    \midrule
    & \textbf{Total} & & & 80 & 112,543 & 27,604 \\
    \bottomrule
    \end{tabularx}
\end{table*}

\begin{table*}[t]
    \centering
    \footnotesize
    \setlength{\tabcolsep}{4pt}
    \caption{The six question tiers, defined by the skill required to answer. Answer types are abbreviated as in \cref{tab:supp_families}.}
    \label{tab:supp_tiers}
    \rowcolors{2}{cyan!10}{white}
    \begin{tabularx}{\textwidth}{l l Y l r r r}
    \toprule
    \rowcolor{white}
    & \textbf{Tier} & \textbf{Skill required} & \textbf{Answer types} & \textbf{Schemas} & \textbf{Train} & \textbf{Test} \\
    \midrule
    T1 & Recognition              & Deciding whether a structure or finding is present, or which one it is, and counting them in a region & Bool, Ch, Cnt, Set & 14 & 22,908 & 5,321 \\
    T2 & Localization             & Placing a structure or finding by tooth identifiers, regions or a 3D box, and identifying the object in a given box & Bool, FDI, Ch, Cnt, Set, Box & 21 & 47,531 & 11,932 \\
    T3 & Measurement              & Estimating and comparing sizes, distances and relative positions & Bool, Ch, Dist & 7 & 5,169 & 1,329 \\
    T4 & Relational/Compositional & Combining several facts: logical operators, comparisons between regions, relations between teeth and restorations, multi-hop reasoning & Bool, Ch, Cnt, Set, Span, ChSet & 12 & 27,664 & 6,605 \\
    T5 & Clinical assessment      & Judging clinical attributes and classifications, \eg, treatment quality, lesion radiodensity, canal course, Cawood--Howell class & Bool, Ch & 15 & 1,984 & 437 \\
    T6 & Synthesis (free text)    & Describing all findings of a jaw, a tooth or a district in a paragraph & Free & 11 & 7,287 & 1,980 \\
    \midrule
    & \textbf{Total} & & & 80 & 112,543 & 27,604 \\
    \bottomrule
    \end{tabularx}
\end{table*}


\subsection{Generation of Negative Answers}
\label{supp:negatives}

A finding missing from the patient graph does not imply that it is missing from the patient: a radiological report describes what the radiologist found relevant, and a segmentation mask covers only the labeled structures within the field of view. Every atomic fact is evaluated with three values: \emph{true} when a finding states it, \emph{false} when a finding states the opposite, and \emph{unknown} otherwise. The program of a question is evaluated with Kleene logic: a disjunction is true if one operand is true, even if the other is unknown, while a count or a list requires that every tooth slot or region it covers is known. A question is generated only when its answer is not unknown. In addition, graph nodes involved in a SHACL warning are never asked about, and absences that a report states only as probable are treated as unknown.

Each schema derives its negative answers from one of the three sources described in \cref{sec:answers} of the main paper, as detailed below, or does not generate negative answers. Overall, 31,643 of the 130,880 structured questions have a negative answer (\emph{no}, an empty list, or a zero count).

\smallskip\noindent\textbf{Explicitly annotated absence.}
\label{supp:neg_explicit}
Tooth status is the only property with explicit annotations of both polarities: presence comes from the segmentation mask and absence from a tooth-absence finding of the reports (including post-extraction sockets). Questions on tooth presence and on the relations built on it (\eg, the neighbors of a tooth, edentulous spans, free-end saddles) therefore have negative answers whenever the opposite finding exists. A slot that is segmented and also reported as missing is flagged by SHACL and left unknown. A slot holding only a root residue is not considered absent, since the root is still present.

\smallskip\noindent\textbf{Absence implied by other findings.}
\label{supp:neg_implied}
Some properties take exactly one value, so that an explicit finding with one value implies that the others are false. This holds for the quadrant and jaw of a restoration, the most specific class of a fixed restoration (\eg, a crown is not a bridge), the quality of a root canal filling (filled to, short of, or beyond the apex), the bucco-lingual course of the mandibular canal, and the support of a crown, which rests either on an implant or on a natural tooth. Nine of these schemas ask about one value and answer \emph{no} when the finding has another value; the other two ask to choose between two values (\eg, \emph{Is the crown at tooth 15 supported by an implant or by a natural tooth?}), so their answer is never negative, but it is determined by the same exclusivity.

\begin{table}[t]
    \centering
    \footnotesize
    \setlength{\tabcolsep}{3.2pt}
    \caption{Top: number of questions after each step. Bottom: accuracy (\%) of the oracle question-only baseline on the candidates $\rightarrow$ on the released questions, per answer type.}
    \rowcolors{2}{cyan!10}{white}
    \label{tab:supp_balancing}
    \begin{tabular}{l r r r}
    \toprule
    \rowcolor{white}
    \textbf{Step} & \textbf{Train} & \textbf{Test} & \textbf{Total} \\
    \midrule
    Candidates                    & 428,449 & 106,779 & 535,228 \\
    One question per fact and scan & 266,306 &  67,183 & 333,489 \\
    Balanced and capped (released) & 112,543 &  27,604 & 140,147 \\
    \quad structured               & 105,256 &  25,624 & 130,880 \\
    \quad free text                &   7,287 &   1,980 &   9,267 \\
    \midrule
    \rowcolor{white}
    \textbf{Oracle question-only (\%)} & \multicolumn{1}{c}{\textbf{Train}} & \multicolumn{1}{c}{\textbf{Test}} & \\
    \midrule
    Boolean        & 83.7 $\rightarrow$ 51.7 & 85.4 $\rightarrow$ 53.4 & \\
    Choice         & 51.6 $\rightarrow$ 33.0 & 54.0 $\rightarrow$ 34.7 & \\
    Count          & 71.7 $\rightarrow$ 37.0 & 74.0 $\rightarrow$ 38.0 & \\
    FDI            &  5.0 $\rightarrow$ \phantom{0}4.9 &  5.0 $\rightarrow$ \phantom{0}4.9 & \\
    FDI set        & 79.0 $\rightarrow$ 46.0 & 79.1 $\rightarrow$ 45.7 & \\
    FDI span set   & 64.0 $\rightarrow$ 50.0 & 63.0 $\rightarrow$ 50.0 & \\
    FDI-choice set & 91.0 $\rightarrow$ 50.0 & 90.6 $\rightarrow$ 50.0 & \\
    \midrule
    \rowcolor{white}
    All            & 78.0 $\rightarrow$ 38.5 & 79.6 $\rightarrow$ 39.4 & \\
    \bottomrule
    \end{tabular}
\end{table}

\newcommand{\qrow}[5]{#1 & #2 & #3 & #4 & #5\\}

\begin{figure*}[t]
    \centering
    \includegraphics[width=\textwidth]{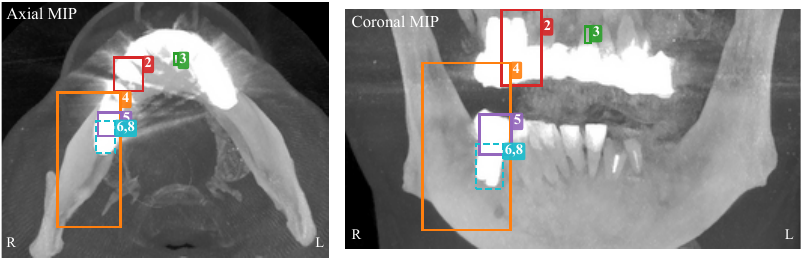}\\[4pt]
    \footnotesize
    \setlength{\tabcolsep}{3.5pt}
    \rowcolors{2}{cyan!10}{white}
    \begin{tabularx}{\textwidth}{r l Y >{\raggedright\arraybackslash}p{4.1cm} l}
    \toprule
    \rowcolor{white}
    & \textbf{Family} & \textbf{Question} & \textbf{Answer} & \textbf{Type} \\
    \midrule
    \qrow{1}{F1 Tooth presence}{Teeth missing in the lower left quadrant: which ones?}{35, 36, 37, 38}{FDI set}
    \qrow{2}{F2 Tooth type}{Box [0.393, 0.699, 0.733, 0.463, 0.781, 1.0]. Tooth type in the box?}{Canine}{Choice}
    \qrow{3}{F3 Pulp}{Localize the pulp chamber and canal space of tooth 21.}{[0.539, 0.764, 0.882, 0.549, 0.791, 0.941]}{Box}
    \qrow{4}{F4 Other anatomical structures}{Box [0.254, 0.367, 0.224, 0.408, 0.695, 0.812]. Which anatomical structure does the marked box delineate?}{Right alveolar canal}{Choice}
    \qrow{5}{F5 Restoration presence and type}{Box [0.354, 0.590, 0.490, 0.410, 0.646, 0.631]. Is the boxed restoration a crown?}{Yes}{Boolean}
    \qrow{6}{F6 Restoration localization}{Which FDI positions in the lower right quadrant have an implant?}{46, 47}{FDI set}
    \qrow{7}{F7 Counting}{How many crowns are present in the lower jaw?}{2}{Count}
    \qrow{8}{F8 Roles and multi-hop relations}{In the lower right quadrant, which absent teeth have been replaced by an implant or a bridge, and by which type of restoration?}{46 (crown, implant), 47 (crown, implant)}{FDI-choice set}
    \bottomrule
    \end{tabularx}
    \caption{Example questions of families F1--F8 on one test scan. Top: axial and coronal maximum intensity projections (R/L: patient's right and left); numbers refer to the rows of the table. Dashed rectangle: the implants replacing teeth 46 and 47 (6, 8).}
    \label{fig:supp_case1}
\end{figure*}

\smallskip\noindent\textbf{Absence from complete-coverage sources.}
\label{supp:neg_coverage}
For some classes of findings, the absence of a finding can be trusted in a given region, which we treat as a closed world. A closed world is applied only to a region the scan covers (the corresponding jawbone is segmented in the mask), in a case with at least one report, and where SHACL raises no warning.
\begin{itemize}
    \item \emph{Classes annotated by both sources} (crowns, bridges and implants). Both the mask and the reports describe them, and together they are taken as complete: a missing finding gives \emph{no} to presence questions and makes counts and lists of these classes determined. This requires the mask.
    \item \emph{Classes annotated only by the reports} (\eg, fillings, endodontic treatments, posts and cores, removable prostheses, caries, periapical lesions, root residues, post-extraction sockets, sinus pathology). 
    The reports describe the same CBCT, so a finding they do not mention is answered \emph{no} to a presence question; since a report may still omit some instances, these classes are never counted or listed. Jaw atrophy and bone lesions are excluded from this rule: they are asked about only where they are reported and what they are like.
    \item \emph{Missing teeth in the lower jaw.} In a lower jaw covered by the mask, a tooth slot that the mask does not segment and that no finding refers to is taken as absent. Over the 527 cases with a mask, the reports confirm the absence of 1,811 of the lower slots that the mask does not segment and describe a tooth in only 24 of them (1.3\%), while the remaining 183 become absences. The rule is not applied to the upper jaw, which is often only partly included in the field of view.
    \item \emph{Cases without a mask} (95 scans). These scans always include both jaws, so the report-only classes are answered \emph{no} in every quadrant, while crowns, bridges and implants, which require the mask, are not.
\end{itemize}


\subsection{Balancing and Answer Distributions}
\label{supp:balancing}

\smallskip\noindent\textbf{Effect of each step.}
\cref{tab:supp_balancing} reports the number of questions after each step of the procedure of \cref{sec:balancing} of the main paper, applied independently to each split. Removing redundant formulations (one question per fact and scan) reduces the 535,228 candidates to 333,489; balancing answers per question text, discarding single-answer texts and capping each schema yield the 140,147 released questions. The free-text candidates (24,694) are not answer-balanced: every description stating at least one finding is kept, together with a small share of descriptions of regions with no finding (\cref{sec:freetext} of the main paper).

\smallskip\noindent\textbf{Oracle question-only baseline.}
To measure how much of the answer can be predicted from the question text alone, we use an oracle question-only baseline: for every distinct question text, it predicts the most frequent answer of that text in the evaluated split, which is the best accuracy any model that ignores the image can reach on that split. Boxes, distances and free-text answers are excluded, as their answers are not drawn from a finite set. On the candidates, this baseline answers 80\% of the test questions correctly; after balancing, 39\%. The reduction holds for every answer type with a finite set of answers (\cref{tab:supp_balancing}, bottom). For Boolean questions it stops slightly above 50\% because a few schemas are not fully balanced (rare-finding schemas, \eg, \schema{S13.10} and \schema{S14.6}, are exempt from balancing). For FDI questions it is close to zero both before and after balancing, since nearly all of them share the same text (``Which tooth is in the box?''); their answer is, however, largely predictable from the box position, which explains the high FDI accuracy of the blind models (\cref{subsec:results} of the main paper).

\begin{figure*}[t]
    \centering
    \includegraphics[width=\textwidth]{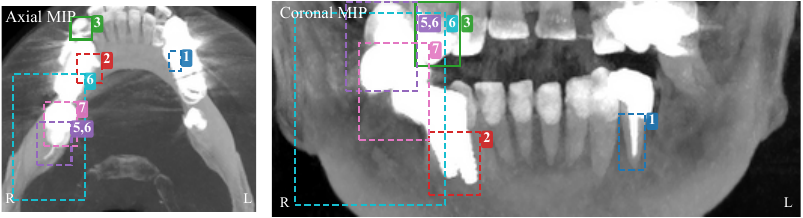}\\[4pt]
    \footnotesize
    \setlength{\tabcolsep}{3.5pt}
    \rowcolors{2}{cyan!10}{white}
    \begin{tabularx}{\textwidth}{r l Y >{\raggedright\arraybackslash}p{5.6cm} l}
    \toprule
    \rowcolor{white}
    & \textbf{Family} & \textbf{Question} & \textbf{Answer} & \textbf{Type} \\
    \midrule
    \qrow{1}{F9 Arch-level reasoning}{Is the tooth immediately distal to tooth 34 present?}{No}{Boolean}
    \qrow{2}{F10 Geometry and measurement}{Which has the greater volume, the implant replacing tooth 45 or the implant replacing tooth 44?}{The implant replacing tooth 44}{Choice}
    \qrow{3}{F11 Grounding}{Box [0.276, 0.868, 0.771, 0.349, 0.956, 1.0]. Looking at the marked box, what number is the tooth you see inside it?\dag}{13}{FDI}
    \qrow{4}{F12 Free-text descriptions}{Describe the prosthetic restorations in the lower jaw.}{Tooth 34 has a crown. In the right lower jaw, a bridge replaces teeth 44, 45 and 46, and a crown on an implant replaces teeth 44 and 45. Teeth 44 and 45 are each replaced by an implant, and both implants are well osseointegrated.}{Free text}
    \qrow{5}{F13 Treatments and pathologies}{What is the apical extent of the root canal filling in tooth 48?}{Filled short of the apex}{Choice}
    \qrow{6}{F14 Mandibular canal}{How close, in millimeters, does tooth 48 get to the nerve canal on the right side of the lower jaw?}{5.6}{Distance}
    \qrow{7}{F15 Impacted and developing teeth}{Which pattern of alveolar bone loss is seen around the 47?}{Vertical defect}{Choice}
    \qrow{8}{F16 Jawbone atrophy and lesions}{How is the alveolar ridge in the region of teeth 35 and 36 classified according to Cawood and Howell?}{class II}{Choice}
    \bottomrule
    \end{tabularx}
    \caption{Example questions of families F9--F16 on a second test scan, shown as in \cref{fig:supp_case1}. Dashed rectangles: tooth 34 (1), the implants replacing teeth 44 and 45 (2), tooth 48 (5, 6), the right mandibular canal (6) and tooth 47 (7).}
    \label{fig:supp_case2}
\end{figure*}

\subsection{Qualitative Examples}
\label{supp:qualitative}

\cref{fig:supp_case1,fig:supp_case2} show one test question for each of the 16 families, taken from two test scans: the first, with implant-supported crowns and several missing teeth, illustrates families F1--F8; the second, with a bridge, implants, root canal treatments and ridge atrophy, illustrates families F9--F16. Questions are shown in the wording of the released dataset, which may be one of the alternative wordings (\dag: wording held out from training). Boxes given in the question or expected as the answer are drawn as solid rectangles, and are written as fractions of the volume extent along the three array axes, as presented to the models. Dashed rectangles mark, for illustration only, structures named in the question (from the segmentation mask); they are not part of the question.

\section{Structured-Answer Metric Formulations}
\label{supp:metrics}

This section details the metrics summarized in \cref{tab:answer_types} of the main paper. For question $i$ of a given answer type, $a_i$ denotes the reference answer and $p_i$ the parsed prediction, and $N$ is the number of scored questions of that type (see \emph{Scored answers} below). Each answer type is scored separately. The test set contains 10,489 Boolean, 3,889 FDI, 3,753 choice, 1,371 count, 532 distance, 4,702 box, 760 FDI-set, 74 FDI-span-set and 54 FDI-choice-set questions.

\smallskip\noindent\textbf{Exact-match accuracy.}
\label{supp:metric_acc}
Boolean, FDI and choice answers are scored by
\begin{equation}
\mathrm{Acc} = \frac{1}{N}\sum_{i=1}^{N} \mathbf{1}\left[p_i = a_i\right].
\label{eq:supp_acc}
\end{equation}
Boolean predictions take values in $\{\text{yes}, \text{no}\}$. An FDI answer is a single permanent tooth in FDI notation (ISO~3950~\citeS{iso3950_supp}): the first digit is the quadrant (1 upper right, 2 upper left, 3 lower left, 4 lower right) and the second the position, from 1 (central incisor) to 8 (third molar). Choice questions are answered with an option letter, which is mapped back to its option; the answer is correct when this is the reference option. Options are shuffled deterministically, seeded by the question identifier, so that every model and run sees the same letters and no option position is favored. Choice questions whose options form an ordered scale (caries severity, canal position, atrophy severity and Cawood--Howell class; 111 test questions) are also scored by exact match: a neighboring value counts as wrong.

\begin{table}[t]
    \centering
    \rowcolors{2}{white}{cyan!10}
    \footnotesize
    \setlength{\tabcolsep}{3pt}
    \caption{Elements compared by the three F1 variants.}
    \label{tab:supp_f1_elements}
    \begin{tabularx}{\columnwidth}{l Y l Y}
    \toprule
    \textbf{Metric} & \textbf{Element} & \textbf{Example} & \textbf{Elements match when} \\
    \midrule
    Set F1  & A tooth & \texttt{34, 35, 36} & The tooth IDs are equal \\
    Span F1 & A span, given by its first and last tooth & \texttt{18-18, 24-28} & Both endpoints are equal \\
    Item F1 & A tooth and its set of attributes & \texttt{36 (crown, implant)} & The tooth and its full attribute set are equal \\
    \bottomrule
    \end{tabularx}
\end{table}

\begin{table}[t]
    \centering
    \rowcolors{2}{cyan!10}{white}
    \footnotesize
    \setlength{\tabcolsep}{3pt}
    \caption{Canonical answer forms accepted by the strict parser, with examples of rejected answers.}
    \label{tab:supp_parser}
    \begin{tabularx}{\columnwidth}{l Y Y}
    \toprule
    \rowcolor{white}
    \textbf{Answer type} & \textbf{Accepted} & \textbf{Rejected (examples)} \\
    \midrule
    Boolean        & \texttt{yes}, \texttt{no} & \texttt{Yes, it is} \\
    Count          & Digits & \texttt{three}, \texttt{3 teeth} \\
    FDI            & \texttt{[1-4][1-8]} & \texttt{Tooth 38}, \texttt{38 or 37}, \texttt{19} \\
    Distance       & Decimal, optional \texttt{mm} & \texttt{about 4.7 mm} \\
    Box            & \texttt{[x, x, x, x, x, x]}, six numbers in $[0,1]$ & Five numbers, no brackets, voxel values above 1 \\
    Choice         & \texttt{B}, \texttt{(B)}, \texttt{B)}, \texttt{B. text}, among the letters shown & The option text alone \\
    FDI set        & Comma-separated tooth IDs, or \texttt{none} & \texttt{34 and 35}, \texttt{[34, 35]} \\
    FDI span set   & Comma-separated \texttt{a-b} spans, or \texttt{none} & \texttt{18} \\
    FDI-choice set & Comma-separated items \texttt{36 (crown, implant)}, or \texttt{none} & \texttt{46 implant}, \texttt{46 (screw)} \\
    \bottomrule
    \end{tabularx}
\end{table}

\smallskip\noindent\textbf{Mean absolute error.}
\label{supp:metric_mae}
Counts and distances are scored by the mean absolute error
\begin{equation}
\mathrm{MAE} = \frac{1}{N}\sum_{i=1}^{N} \lvert p_i - a_i \rvert .
\label{eq:supp_mae}
\end{equation}
Counts are whole numbers of teeth or findings in a region. Distance questions ask for the shortest distance, in millimeters, between a tooth and the mandibular canal, measured on the segmentation masks. Reference distances are given with one decimal, and predictions are rounded to one decimal before scoring. As a result, 0.1\,mm is the smallest error the metric can register: a prediction that matches the reference to one decimal scores 0. The two errors are reported separately and never averaged together, since one is expressed in items and the other in millimeters.

\smallskip\noindent\textbf{3D intersection over union.}
\label{supp:metric_iou}
A box is described by two opposite corners, $b = (x_{\min}, y_{\min}, z_{\min}, x_{\max}, y_{\max}, z_{\max})$. Each coordinate is divided by the size of the scan along its axis, so all values lie in $[0,1]$ and $(0,0,0,1,1,1)$ is the whole scan. Boxes are computed from the segmentation masks: if a structure occupies voxels $i_{\min}$ to $i_{\max}$ along an axis with $n$ voxels, its box spans from $i_{\min}/n$ to $(i_{\max}+1)/n$ along that axis, rounded to three decimals. The same conversion is applied to reference boxes and to boxes given as input in a question, so box answers do not depend on the size of the scan or on the input resolution of each model. The axes follow the orientation stored in the scan header (LAS in ToothFairy4): $x$ points to the patient's left, $y$ to the front and $z$ upwards; left and right always refer to the patient.

Let $A$ be the reference box and $P$ the predicted box. For an axis $d \in \{x,y,z\}$, we write $A_d^{\min}$ and $A_d^{\max}$ for the minimum and maximum coordinates of $A$ along $d$ (\eg, $A_x^{\min} = x_{\min}$ of box $A$), and likewise $P_d^{\min}$ and $P_d^{\max}$ for $P$. The volume of a box is the product of its side lengths, $\mathrm{vol}(A) = \prod_{d} (A_d^{\max} - A_d^{\min})$, and the same for $\mathrm{vol}(P)$. Along each axis $d$, the two boxes overlap by
\begin{equation}
\ell_d = \max\!\big(0,\; \min(A_d^{\max}, P_d^{\max}) - \max(A_d^{\min}, P_d^{\min})\big),
\label{eq:supp_inter}
\end{equation}
which is 0 when they do not overlap along that axis. The volume they share is $\mathrm{vol}(A \cap P) = \ell_x \ell_y \ell_z$, and
\begin{equation}
\mathrm{IoU}(A,P) = \frac{\mathrm{vol}(A \cap P)}{\mathrm{vol}(A) + \mathrm{vol}(P) - \mathrm{vol}(A \cap P)},
\label{eq:supp_iou}
\end{equation}
\ie, the shared volume divided by the volume covered by either box. The reported score is the mean IoU over all box questions, with no threshold. Boxes that do not overlap score 0, and so does an invalid predicted box, \ie, one whose minimum is not smaller than its maximum along some axis.

\begin{table*}[t]
    \centering
    \footnotesize
    \setlength{\tabcolsep}{4pt}
    \caption{Perturbation categories.}
    \label{tab:supp_pert_categories}
    \rowcolors{2}{cyan!10}{white}
    \begin{tabularx}{\textwidth}{l Y l}
    \toprule
    \rowcolor{white}
    \textbf{Category} & \textbf{Edit} & \textbf{Unit} \\
    \midrule
    \multicolumn{3}{@{}l}{\emph{Clinically significant (score should drop)}} \\
    Wrong tooth & A tooth number is replaced by another tooth of the same jaw that the reference does not name; in a sentence without a tooth number, left and right are swapped, otherwise upper and lower jaw & Sentence \\
    Negation & The verb is negated (``has a'' $\to$ ``has no'', ``is'' $\to$ ``is not''); a negative sentence becomes a positive claim & Sentence \\
    Severity & mild $\to$ severe, moderate $\to$ mild, severe $\to$ mild & Sentence \\
    Finding dropped & All sentences of one finding are removed; at level \emph{all}, one finding is left & Finding \\
    Finding added & A finding from another scan's question of the same schema is added, in the same jaw or side and on teeth the reference does not name (moved onto the asked tooth for single-tooth questions); at most as many as the reference has findings & Finding \\
    \midrule
    \multicolumn{3}{@{}l}{\emph{Meaning-preserving (score should stay)}} \\
    Synonym & One phrase is replaced by an exact synonym from a fixed list of 23 pairs (``caries'' $\to$ ``decay'', ``mandibular canal'' $\to$ ``inferior alveolar canal'', ``is missing'' $\to$ ``is absent'') & Sentence \\
    Normal statement & A normal or negative statement within the scope of the question that the reference does not contradict is added (``Tooth 47 has no caries.''); at most as many as the reference has sentences & Sentence added \\
    Out-of-scope & A true finding of the same scan concerning the other jaw is added: correct, but not asked; same cap & Sentence added \\
    \bottomrule
    \end{tabularx}
\end{table*}

\begin{table*}[t]
    \centering
    \footnotesize
    \colorlet{pertbg}{cyan!10}%
    \caption{Perturbation study: mean score of each metric when one, half or all of the possible edits of a category are applied (number of questions in parentheses). Unperturbed answers score 1 on every metric. A suitable metric decreases in the upper block and stays close to 1 in the lower block. RadGraph P/C: partial/complete RadGraph F1.}
    \label{tab:supp_pert_results}
    \setlength{\tabcolsep}{2.8pt}
    \begin{tabular}{@{}l*{4}{>{\columncolor{pertbg}}c>{\columncolor{pertbg}}c>{\columncolor{pertbg}}cccc}@{}}
    \toprule
    & \multicolumn{3}{>{\columncolor{pertbg}}c}{\textbf{BLEU-4}} & \multicolumn{3}{c}{\textbf{ROUGE-L}} & \multicolumn{3}{>{\columncolor{pertbg}}c}{\textbf{METEOR}} & \multicolumn{3}{c}{\textbf{BioBERTScore}} & \multicolumn{3}{>{\columncolor{pertbg}}c}{\textbf{RaTEScore}} & \multicolumn{3}{c}{\textbf{RadGraph P}} & \multicolumn{3}{>{\columncolor{pertbg}}c}{\textbf{RadGraph C}} & \multicolumn{3}{c}{\textbf{GREEN}} \\
    \textbf{Category} & {\scriptsize One} & {\scriptsize Half} & {\scriptsize All} & {\scriptsize One} & {\scriptsize Half} & {\scriptsize All} & {\scriptsize One} & {\scriptsize Half} & {\scriptsize All} & {\scriptsize One} & {\scriptsize Half} & {\scriptsize All} & {\scriptsize One} & {\scriptsize Half} & {\scriptsize All} & {\scriptsize One} & {\scriptsize Half} & {\scriptsize All} & {\scriptsize One} & {\scriptsize Half} & {\scriptsize All} & {\scriptsize One} & {\scriptsize Half} & {\scriptsize All} \\
    \midrule
    \multicolumn{25}{@{}l}{\emph{Clinically significant (score should drop)}} \\
    \enspace Wrong tooth (489) & .91 & .84 & .72 & .96 & .92 & .87 & .96 & .93 & .89 & .99 & .98 & .98 & .98 & .97 & .94 & .86 & .78 & .67 & .84 & .73 & .59 & .62 & .39 & .09 \\
    \enspace Negation (492) & .89 & .81 & .68 & .96 & .94 & .90 & .98 & .97 & .96 & .98 & .97 & .95 & .97 & .95 & .91 & .80 & .67 & .51 & .79 & .65 & .49 & .67 & .43 & .00 \\
    \enspace Severity (77) & .94 & .94 & .93 & .97 & .97 & .96 & .97 & .97 & .97 & .99 & .99 & .99 & .93 & .93 & .92 & .87 & .87 & .85 & .88 & .87 & .86 & .69 & .68 & .63 \\
    \enspace Finding dropped (375) & .60 & .43 & .19 & .79 & .69 & .46 & .67 & .54 & .32 & .93 & .91 & .80 & .94 & .93 & .86 & .66 & .57 & .38 & .63 & .53 & .35 & .70 & .58 & .35 \\
    \enspace Finding added (404) & .65 & .58 & .48 & .78 & .73 & .65 & .84 & .81 & .77 & .93 & .92 & .89 & .91 & .90 & .88 & .67 & .61 & .56 & .65 & .59 & .53 & .71 & .66 & .56 \\
    \midrule
    \multicolumn{25}{@{}l}{\emph{Meaning-preserving (score should stay)}} \\
    \enspace Synonym (437) & .89 & .85 & .76 & .95 & .93 & .89 & .95 & .94 & .90 & .98 & .97 & .96 & .95 & .94 & .89 & .81 & .77 & .68 & .78 & .73 & .61 & .98 & .98 & .98 \\
    \enspace Normal statement (492) & .76 & .71 & .62 & .86 & .83 & .76 & .91 & .90 & .86 & .95 & .95 & .93 & .97 & .96 & .95 & .75 & .72 & .66 & .74 & .70 & .64 & .98 & .98 & .99 \\
    \enspace Out-of-scope (268) & .79 & .70 & .59 & .89 & .83 & .74 & .91 & .86 & .82 & .96 & .94 & .92 & .93 & .91 & .88 & .73 & .66 & .59 & .72 & .64 & .56 & .98 & .98 & .98 \\
    \bottomrule
    \end{tabular}
\end{table*}

\smallskip\noindent\textbf{Set, span and item F1.}
\label{supp:metric_f1}
List answers are compared as sets. For a reference set $A$ and a predicted set $P$,
\begin{gather}
\mathrm{Prec} = \frac{\lvert A \cap P\rvert}{\lvert P\rvert}, \qquad
\mathrm{Rec} = \frac{\lvert A \cap P\rvert}{\lvert A\rvert}, \nonumber\\
F_1(A,P) = \frac{2\,\mathrm{Prec}\cdot\mathrm{Rec}}{\mathrm{Prec}+\mathrm{Rec}} = \frac{2\,\lvert A \cap P\rvert}{\lvert A\rvert + \lvert P\rvert},
\label{eq:supp_f1}
\end{gather}
with $F_1(\emptyset,\emptyset) = 1$ and $F_1 = 0$ when exactly one of the two sets is empty. The reported score is the mean of the per-question $F_1$. Set, span and item F1 differ only in what constitutes an element (\cref{tab:supp_f1_elements}). Span questions ask for the edentulous spans of a region, each given by its first and last missing tooth; FDI-choice questions ask which missing teeth were replaced and by what (crown, bridge, implant). Matching is exact per element: a span with one wrong endpoint, or a tooth with a missing or extra attribute, does not count. Order and duplicates are ignored. An empty answer (\texttt{none}) is valid and can be correct, \eg, when a region has no edentulous span. For example, the FDI set $\{34,35,36\}$ against the prediction $\{35,36,37\}$ gives $F_1 = 2\cdot 2/(3+3) = 0.67$; the span \texttt{24-27} against \texttt{24-26} gives $F_1 = 0$, since one endpoint differs; and the item \texttt{46 (implant)} against \texttt{46 (crown)} gives $F_1 = 0$, since the attribute sets differ.

\smallskip\noindent\textbf{Scored answers.}
\label{supp:metric_parsing}
The content after the final \texttt{ANSWER:} is read by a strict, regular-expression-based parser that accepts only the canonical form of the answer type (\cref{tab:supp_parser}); only letter case, surrounding spaces and a final full stop are tolerated. If parsing fails, an LLM rewrites the response into the canonical form and the strict parser is applied again. The LLM receives the question and the response, never the reference answer. Each prediction is recorded as parsed directly, recovered by the LLM fallback, or unreadable. For accuracy, F1 and 3D IoU, $N$ includes every test question of the answer type and an unreadable prediction scores 0; MAE, which has no natural worst-case value, is computed over readable predictions only. For the zero-shot setting, \cref{tab:main_answer_types} of the main paper additionally reports, in parentheses, the percentage of parseable answers and the score computed on those answers alone.


\section{GREEN Validation via Perturbation Study}
\label{supp:green}

The main paper (\cref{subsec:freetext_eval}) argues that lexical metrics primarily reward surface overlap, penalize equivalent formulations, and remain relatively insensitive to clinically critical changes such as negation, an incorrect tooth identifier or an altered finding attribute. We test this claim, and the suitability of GREEN for ToothFairy-VQA, with a controlled perturbation study: a reference description is edited in a controlled way and the edited text is scored against the original reference by each metric. Since the clinical effect of each edit is known by construction, a suitable metric should \emph{drop} when the edit introduces a clinically significant error (wrong tooth, negation, wrong severity, missing or invented finding) and \emph{stay close to 1} when the edit preserves the clinical meaning (synonym, added normal statement, added true statement outside the question).

\begin{table*}[t]
    \centering
    \footnotesize
    \setlength{\tabcolsep}{4pt}
    \renewcommand{\arraystretch}{1.1}
    \caption{Architectural elements of the baselines and fine-tuning hyperparameters.}
    \label{tab:supp_hparams}
    \rowcolors{2}{cyan!10}{white}
    \begin{tabularx}{\textwidth}{l YYYY}
    \toprule
    \rowcolor{white}
    & \textbf{Med3DVLM} & \textbf{RadFM} & \textbf{M3D-LaMed} & \textbf{CT-CHAT} \\
    \midrule
    Vision encoder (frozen) & DCFormer (SigLIP) & 3D ViT & 3D ViT (M3D-CLIP) & CT-ViT (CT-CLIP) \\
    Projector (trained) & MLP-Mixer & Perceiver + FC & Spatial pooling + MLP & Attention pooling \\
    LLM (trained with LoRA) & Qwen2.5-7B & Llama-13B & Llama-2-7B & Llama-3.1-8B-Instruct \\
    Pretraining data & M3D-Data (CT) & MedMD (2D + 3D) & M3D-Data (CT) & CT-RATE (chest CT) \\
    Image tokens & 256 & 32 & 256 & 256 \\
    \midrule
    LoRA rank / $\alpha$ & 16 / 32 & 16 / 32 & 16 / 32 & 128 / 256 (upstream) \\
    Trainable / total parameters & 87.6M / 7.8B & 104.3M / 13.4B & 59.9M / 7.0B & 355.6M / 8.4B \\
    Precision & fp32 & fp32 + bf16 autocast & fp32 & fp32 + bf16 autocast \\
    Max.\ sequence length (tokens) & 512 & 512 & 576 & 2048 \\
    \bottomrule
    \end{tabularx}
\end{table*}

\smallskip\noindent\textbf{Setup.}
We select 492 of the 1,980 free-text test questions. One question is kept per distinct reference, where two references that differ only in tooth numbers or side count as the same, and at most 60 questions are drawn at random (seed 0) per question schema, so that the single-tooth schemas (64\% of the free-text test set) do not dominate. The selection covers all 11 free-text schemas, with between 5 and 60 questions each. A reference contains 5.3 atomic findings on average, and 7 references describe a region with no finding. The reference text consists of the atomic findings of the question, rendered as one template sentence each and joined by spaces; this is the same list that the GREEN evaluator receives as reference. The candidate text is an edited copy of this reference.

Each category is applied at three levels. The edits a category can make in a reference are put in a seeded random order, and the variants apply the first edit (\emph{one}), half of the edits rounded up (\emph{half}), and all of them (\emph{all}); each level contains the edits of the level below. As a control, the unedited reference is scored against itself. A category is applied only to the questions it fits (\eg, severity requires a severity word), so the number of questions differs per category. In total, the study comprises 9,594 variants, corresponding to 7,423 distinct (question, text) pairs scored by each metric.

\smallskip\noindent\textbf{Perturbation categories.}
\cref{tab:supp_pert_categories} lists the eight categories. The last two meaning-preserving categories should leave the score unchanged because the reference lists every known finding within the scope of the question: a normal statement that does not contradict it agrees with it, and a true statement outside the scope is neither a matched finding nor an error for that question. GREEN, as defined in the main paper, records both kinds of statement separately from the score.

\smallskip\noindent\textbf{Metrics compared.}
We compare GREEN with the clinician-calibrated prompt and GPT-6 Luna evaluator of ToothFairy-Bench against seven reference-based metrics: BLEU-4~\citeS{papineni2002bleu},  ROUGE-L~\citeS{lin2004rouge}, METEOR~\citeS{banerjee2005meteor}, BioBERTScore (\ie, BERTScore~\citeS{zhang2020bertscore} F1 computed with BioBERT~\citeS{lee2020biobert}, using \texttt{dmis-lab/biobert-v1.1}, layer 9, no idf weighting, no baseline rescaling), RaTEScore~\citeS{zhao2024ratescore},  and RadGraph F1~\citeS{jain2021radgraph} at the partial and complete levels. Each score in \cref{tab:supp_pert_results} is the plain mean over the questions the category applies to.

\smallskip\noindent\textbf{Results.}
\cref{tab:supp_pert_results} supports the claims of the main paper. On clinically significant edits, GREEN drops and decreases monotonically from \emph{one} to \emph{all}, falling close to 0 when every tooth number is wrong or every finding is negated; the other metrics barely move, and the lexical ones even score a fully negated description about as high as a harmless rewording. On meaning-preserving edits, GREEN stays close to the control, while the other metrics penalize them about as much as the errors. The drops of GREEN on severity, dropped and added findings are partial by design, since the affected findings, or the remaining ones, are still matched.

\section{Implementation Details}
\label{supp:implementation}

\smallskip \noindent \textbf{Shared Training Protocol.}
All four models are fine-tuned with the same recipe, while keeping their own architecture, input format and chat template (\cref{tab:supp_hparams}). The vision encoder is frozen, the projector is trained in full, and the language model is adapted with LoRA on all its linear layers. We use rank 16 and $\alpha=32$, except for CT-CHAT, whose upstream fine-tuning already uses LoRA and for which we keep its values (rank 128, $\alpha=256$). Training runs for two epochs with AdamW, a cosine schedule with a peak learning rate of $5\times10^{-5}$ after a warm-up over the first 3\% of the steps, no weight decay and an effective batch size of 16 (batch 8, two accumulation steps), on a single NVIDIA RTX PRO 6000 GPU (96\,GB), with seed 42 and no truncation of training samples. 
We use a validation set of 10\% of the training scans (11,779 questions), split by patient. 
Training uses the standard autoregressive cross-entropy loss on the answer, which is the structured answer for closed questions and the reference paragraph for free-text questions.

\begin{table*}[t]
    \centering
    \caption{Fine-tuned models on test questions with wordings held out from training; in parentheses, the difference from the test questions with wordings seen in training. The first row gives the number of questions with unseen / seen wordings.}
    \label{tab:supp_heldout}
    \begingroup
    \scriptsize
    \setlength{\tabcolsep}{3.5pt}
    \begin{tabular}{l@{\hspace{6pt}}cccccccccc}
    \toprule
    & \multicolumn{3}{c}{\textbf{Accuracy (\%) $\uparrow$}} & \multicolumn{2}{c}{\textbf{MAE $\downarrow$}} &
    \multicolumn{3}{c}{\textbf{F1 (\%) $\uparrow$}} & \textbf{3D IoU $\uparrow$} & \textbf{GREEN $\uparrow$} \\
    \cmidrule(lr){2-4}\cmidrule(lr){5-6}\cmidrule(lr){7-9}\cmidrule(lr){10-10}\cmidrule(l){11-11}
    & \textbf{Yes/No} & \textbf{FDI} & \textbf{Choice} & \textbf{Count} & \textbf{Distance} & \textbf{FDI set} & \textbf{Span set} & \textbf{Choice set} & \textbf{Box} & \textbf{Free text} \\
    \midrule
    \multicolumn{1}{@{}l}{\textit{Questions (unseen / seen)}} & \nq{2,617 / 7,872} & \nq{972 / 2,917} & \nq{929 / 2,824} & \nq{341 / 1,030} & \nq{133 / 399} & \nq{187 / 573} & \nq{18 / 56} & \nq{13 / 41} & \nq{1,174 / 3,528} & \nq{490 / 1,490} \\
    \midrule
    \rowcolor{cyan!10}
    Med3DVLM & \sd{80.4}{$+$0.5} & \sd{86.8}{$+$0.4} & \sd{82.8}{$+$0.5} & \sd{0.46}{$-$0.02} & \sd{1.58}{$+$0.01} & \sd{67.0}{$+$2.0} & \sd{63.3}{$+$3.5} & \sd{69.2}{$+$18.8} & \sd{32.3}{$-$0.4} & \sd{41.0}{$+$1.9} \\
    \rowcolor{white}
    RadFM & \sd{74.6}{$-$0.8} & \sd{83.4}{$+$1.6} & \sd{78.5}{$-$1.3} & \sd{0.65}{$+$0.08} & \sd{1.49}{$-$0.08} & \sd{63.9}{$+$4.9} & \sd{43.9}{$-$4.1} & \sd{38.5}{$-$1.0} & \sd{27.5}{$-$0.4} & \sd{36.3}{$-$1.9} \\
    \rowcolor{cyan!10}
    M3D-LaMed & \sd{78.5}{$-$0.2} & \sd{79.8}{$-$1.5} & \sd{42.7}{$+$2.2} & \sd{0.46}{$-$0.04} & \sd{1.55}{$+$0.04} & \sd{65.2}{$+$1.5} & \sd{44.4}{$-$15.4} & \sd{53.8}{$+$9.5} & \sd{28.8}{$-$0.8} & \sd{38.5}{$-$0.5} \\
    \rowcolor{white}
    CT-CHAT & \sd{74.0}{$+$0.8} & \sd{74.8}{$-$1.3} & \sd{80.6}{$+$1.4} & \sd{0.71}{$+$0.02} & \sd{1.57}{$+$0.02} & \sd{61.5}{$+$5.4} & \sd{45.8}{$-$4.0} & \sd{38.5}{$-$1.0} & \sd{23.8}{$+$0.3} & \sd{38.0}{$+$1.7} \\
    \bottomrule
    \end{tabular}
    \endgroup
\end{table*}

\begin{table*}[t]
    \centering
    \caption{Results of the fine-tuned models by question tier (\cref{tab:supp_tiers}); in parentheses, the difference with respect to the blind fine-tuning. Each answer type is scored with its own metric, as in \cref{tab:main_answer_types}. Grey italic numbers give the test questions of each answer type in the group.}
    \label{tab:supp_tiers_results}
    \begingroup
    \scriptsize
    \setlength{\tabcolsep}{3.5pt}
    \begin{tabular}{l@{\hspace{6pt}}cccccccccc}
    \toprule
    & \multicolumn{3}{c}{\textbf{Accuracy (\%) $\uparrow$}} & \multicolumn{2}{c}{\textbf{MAE $\downarrow$}} &
    \multicolumn{3}{c}{\textbf{F1 (\%) $\uparrow$}} & \textbf{3D IoU $\uparrow$} & \textbf{GREEN $\uparrow$} \\
    \cmidrule(lr){2-4}\cmidrule(lr){5-6}\cmidrule(lr){7-9}\cmidrule(lr){10-10}\cmidrule(l){11-11}
    & \textbf{Yes/No} & \textbf{FDI} & \textbf{Choice} & \textbf{Count} & \textbf{Distance} & \textbf{FDI set} & \textbf{Span set} & \textbf{Choice set} & \textbf{Box} & \textbf{Free text} \\
    \midrule
    \rowcolor{white}
    \multicolumn{1}{l}{\textbf{T1 Recognition}} & \nq{4,684} &  & \nq{19} & \nq{400} &  & \nq{218} &  &  &  &  \\
    \rowcolor{white}
    \quad Med3DVLM & \sd{78.0}{$+$11.5} & -- & \sd{42.1}{$+$10.5} & \sd{0.76}{$-$0.92} & -- & \sd{70.7}{$+$19.0} & -- & -- & -- & -- \\
    \rowcolor{white}
    \quad RadFM & \sd{73.7}{$+$8.6} & -- & \sd{36.8}{$-$5.3} & \sd{0.94}{$-$0.77} & -- & \sd{62.6}{$+$6.7} & -- & -- & -- & -- \\
    \rowcolor{white}
    \quad M3D-LaMed & \sd{77.0}{$+$12.4} & -- & \sd{21.1}{$-$10.5} & \sd{0.81}{$-$0.65} & -- & \sd{69.7}{$+$22.8} & -- & -- & -- & -- \\
    \rowcolor{white}
    \quad CT-CHAT & \sd{71.5}{$+$20.3} & -- & \sd{31.6}{0.0} & \sd{1.10}{$-$0.42} & -- & \sd{60.7}{$+$19.2} & -- & -- & -- & -- \\
    \midrule
    \rowcolor{cyan!10}
    \multicolumn{1}{l}{\textbf{T2 Localization}} & \nq{249} & \nq{3,889} & \nq{2,808} & \nq{2} &  & \nq{282} &  &  & \nq{4,702} &  \\
    \rowcolor{cyan!10}
    \quad Med3DVLM & \sd{83.9}{$+$1.6} & \sd{86.6}{$+$12.7} & \sd{94.2}{$+$2.7} & \sd{0.50}{0.00} & -- & \sd{59.8}{$+$15.3} & -- & -- & \sd{32.6}{$+$10.8} & -- \\
    \rowcolor{cyan!10}
    \quad RadFM & \sd{71.9}{$-$2.0} & \sd{82.2}{$+$7.1} & \sd{91.1}{$+$1.8} & \sd{0.50}{0.00} & -- & \sd{55.9}{$+$6.0} & -- & -- & \sd{27.8}{$+$5.5} & -- \\
    \rowcolor{cyan!10}
    \quad M3D-LaMed & \sd{75.1}{$+$2.4} & \sd{81.0}{$+$7.2} & \sd{39.4}{$+$7.1} & \sd{0.50}{0.00} & -- & \sd{55.6}{$+$8.2} & -- & -- & \sd{29.4}{$+$7.3} & -- \\
    \rowcolor{cyan!10}
    \quad CT-CHAT & \sd{83.1}{$+$11.6} & \sd{75.8}{$+$1.1} & \sd{90.5}{$+$0.2} & \sd{0.50}{0.00} & -- & \sd{52.4}{$+$7.2} & -- & -- & \sd{23.6}{$+$6.8} & -- \\
    \midrule
    \rowcolor{white}
    \multicolumn{1}{l}{\textbf{T3 Measurement}} & \nq{284} &  & \nq{513} &  & \nq{532} &  &  &  &  &  \\
    \rowcolor{white}
    \quad Med3DVLM & \sd{79.9}{$+$12.7} & -- & \sd{50.7}{$-$0.8} & -- & \sd{1.57}{$-$0.08} & -- & -- & -- & -- & -- \\
    \rowcolor{white}
    \quad RadFM & \sd{57.4}{$+$1.1} & -- & \sd{48.1}{$-$1.0} & -- & \sd{1.55}{$-$0.08} & -- & -- & -- & -- & -- \\
    \rowcolor{white}
    \quad M3D-LaMed & \sd{67.3}{$+$3.5} & -- & \sd{49.9}{$-$3.7} & -- & \sd{1.52}{$-$0.11} & -- & -- & -- & -- & -- \\
    \rowcolor{white}
    \quad CT-CHAT & \sd{78.9}{$+$10.9} & -- & \sd{47.0}{$-$3.5} & -- & \sd{1.55}{$-$0.12} & -- & -- & -- & -- & -- \\
    \midrule
    \rowcolor{cyan!10}
    \multicolumn{1}{l}{\textbf{T4 Relational/Composit.}} & \nq{5,108} &  & \nq{140} & \nq{969} &  & \nq{260} & \nq{74} & \nq{54} &  &  \\
    \rowcolor{cyan!10}
    \quad Med3DVLM & \sd{82.0}{$+$9.6} & -- & \sd{48.6}{$+$7.9} & \sd{0.36}{$-$0.30} & -- & \sd{67.4}{$+$14.2} & \sd{60.7}{$+$19.4} & \sd{54.9}{$+$14.8} & -- & -- \\
    \rowcolor{cyan!10}
    \quad RadFM & \sd{77.7}{$+$7.1} & -- & \sd{37.1}{$+$4.3} & \sd{0.45}{$-$0.24} & -- & \sd{62.8}{$+$6.5} & \sd{47.0}{$+$3.7} & \sd{39.2}{$-$3.7} & -- & -- \\
    \rowcolor{cyan!10}
    \quad M3D-LaMed & \sd{81.1}{$+$10.3} & -- & \sd{40.0}{$+$3.6} & \sd{0.36}{$-$0.30} & -- & \sd{68.6}{$+$14.1} & \sd{56.1}{$+$11.4} & \sd{46.6}{$+$6.5} & -- & -- \\
    \rowcolor{cyan!10}
    \quad CT-CHAT & \sd{74.6}{$+$21.9} & -- & \sd{42.9}{$+$3.6} & \sd{0.52}{$-$0.67} & -- & \sd{60.1}{$+$24.8} & \sd{48.8}{$+$27.5} & \sd{39.2}{$-$9.0} & -- & -- \\
    \midrule
    \rowcolor{white}
    \multicolumn{1}{l}{\textbf{T5 Clinical assessment}} & \nq{164} &  & \nq{273} &  &  &  &  &  &  &  \\
    \rowcolor{white}
    \quad Med3DVLM & \sd{68.9}{$+$10.4} & -- & \sd{41.0}{$+$1.1} & -- & -- & -- & -- & -- & -- & -- \\
    \rowcolor{white}
    \quad RadFM & \sd{72.0}{$+$15.9} & -- & \sd{42.5}{$+$1.5} & -- & -- & -- & -- & -- & -- & -- \\
    \rowcolor{white}
    \quad M3D-LaMed & \sd{74.4}{$+$15.2} & -- & \sd{44.0}{$+$4.0} & -- & -- & -- & -- & -- & -- & -- \\
    \rowcolor{white}
    \quad CT-CHAT & \sd{67.7}{$+$15.9} & -- & \sd{50.5}{$+$8.8} & -- & -- & -- & -- & -- & -- & -- \\
    \midrule
    \rowcolor{cyan!10}
    \multicolumn{1}{l}{\textbf{T6 Synthesis (free text)}} &  &  &  &  &  &  &  &  &  & \nq{1,980} \\
    \rowcolor{cyan!10}
    \quad Med3DVLM & -- & -- & -- & -- & -- & -- & -- & -- & -- & \sd{39.6}{$+$4.4} \\
    \rowcolor{cyan!10}
    \quad RadFM & -- & -- & -- & -- & -- & -- & -- & -- & -- & \sd{37.7}{$+$2.9} \\
    \rowcolor{cyan!10}
    \quad M3D-LaMed & -- & -- & -- & -- & -- & -- & -- & -- & -- & \sd{38.9}{$+$3.7} \\
    \rowcolor{cyan!10}
    \quad CT-CHAT & -- & -- & -- & -- & -- & -- & -- & -- & -- & \sd{36.7}{$+$1.0} \\
    \bottomrule
    \end{tabular}
    \endgroup
\end{table*}

\smallskip \noindent \textbf{Model-Specific Configurations and Preprocessing.}
Every model receives the whole scan resized to its fixed input size, without cropping, padding, flipping or reorientation: the array axes are kept as stored in the NIfTI file (LAS). Since the whole extent of the scan is kept, a box given as fractions of the scan (\cref{sec:taxonomy} of the main paper) is the same fraction of the model input, for every scan and every model. Intensities are normalized as in each model's pretraining. 
We prepend one line to the unchanged benchmark prompt (``Voxel spacing [i, j, k]: $a\times b\times c$\,mm'') to give the scan-specific voxel spacing after anisotropic resizing, enabling the model to convert voxels to millimeters for distance questions. Augmentation is limited to random intensity scaling and shifting when used in the upstream recipe. We omit flips and rotations because many answers depend on laterality and position. The source CBCTs have isotropic voxels of 0.175--0.3\,mm, a field of view of about 8--15\,cm, and from 160 to 850 slices.

\section{Additional Results}
\label{supp:results}

All results use the test split and the answer-type-specific metrics defined in \cref{tab:answer_types}. We report each metric separately, without averaging across answer types, and compare against blind controls to assess the contribution of visual input.

\begin{table*}[t]
    \centering
    \caption{Results of the fine-tuned models by question family, F1--F8 (\cref{tab:supp_families}); in parentheses, the difference with respect to the blind fine-tuning. Each answer type is scored with its own metric, as in \cref{tab:main_answer_types}. Grey italic numbers give the test questions of each answer type.}
    \label{tab:supp_families_results_a}
    \begingroup
    \scriptsize
    \setlength{\tabcolsep}{3.5pt}
    \begin{tabular}{l@{\hspace{6pt}}cccccccccc}
    \toprule
    & \multicolumn{3}{c}{\textbf{Accuracy (\%) $\uparrow$}} & \multicolumn{2}{c}{\textbf{MAE $\downarrow$}} &
    \multicolumn{3}{c}{\textbf{F1 (\%) $\uparrow$}} & \textbf{3D IoU $\uparrow$} & \textbf{GREEN $\uparrow$} \\
    \cmidrule(lr){2-4}\cmidrule(lr){5-6}\cmidrule(lr){7-9}\cmidrule(lr){10-10}\cmidrule(l){11-11}
    & \textbf{Yes/No} & \textbf{FDI} & \textbf{Choice} & \textbf{Count} & \textbf{Distance} & \textbf{FDI set} & \textbf{Span set} & \textbf{Choice set} & \textbf{Box} & \textbf{Free text} \\
    \midrule
    \rowcolor{white}
    \multicolumn{1}{l}{\textbf{F1 Tooth presence}} & \nq{4,078} &  & \nq{106} & \nq{263} &  & \nq{218} &  &  &  &  \\
    \rowcolor{white}
    \quad Med3DVLM & \sd{85.1}{$+$9.8} & -- & \sd{45.3}{$+$11.3} & \sd{0.86}{$-$1.26} & -- & \sd{70.7}{$+$19.0} & -- & -- & -- & -- \\
    \rowcolor{white}
    \quad RadFM & \sd{80.4}{$+$7.2} & -- & \sd{31.1}{$+$4.7} & \sd{1.12}{$-$1.10} & -- & \sd{62.6}{$+$6.7} & -- & -- & -- & -- \\
    \rowcolor{white}
    \quad M3D-LaMed & \sd{84.5}{$+$11.2} & -- & \sd{37.7}{$+$6.6} & \sd{0.91}{$-$0.94} & -- & \sd{69.7}{$+$22.8} & -- & -- & -- & -- \\
    \rowcolor{white}
    \quad CT-CHAT & \sd{76.8}{$+$26.6} & -- & \sd{37.7}{$+$0.9} & \sd{1.34}{$-$0.58} & -- & \sd{60.7}{$+$19.2} & -- & -- & -- & -- \\
    \midrule
    \rowcolor{cyan!10}
    \multicolumn{1}{l}{\textbf{F2 Tooth type}} & \nq{714} &  & \nq{1,986} & \nq{969} &  &  &  &  &  &  \\
    \rowcolor{cyan!10}
    \quad Med3DVLM & \sd{84.3}{$+$7.7} & -- & \sd{93.8}{$+$3.8} & \sd{0.36}{$-$0.30} & -- & -- & -- & -- & -- & -- \\
    \rowcolor{cyan!10}
    \quad RadFM & \sd{79.8}{$+$5.2} & -- & \sd{91.7}{$+$2.8} & \sd{0.45}{$-$0.24} & -- & -- & -- & -- & -- & -- \\
    \rowcolor{cyan!10}
    \quad M3D-LaMed & \sd{84.0}{$+$9.2} & -- & \sd{38.2}{$+$6.4} & \sd{0.36}{$-$0.30} & -- & -- & -- & -- & -- & -- \\
    \rowcolor{cyan!10}
    \quad CT-CHAT & \sd{75.9}{$+$24.1} & -- & \sd{89.5}{$+$0.7} & \sd{0.52}{$-$0.67} & -- & -- & -- & -- & -- & -- \\
    \midrule
    \rowcolor{white}
    \multicolumn{1}{l}{\textbf{F3 Pulp}} &  & \nq{1,804} & \nq{191} &  &  &  &  &  & \nq{1,807} &  \\
    \rowcolor{white}
    \quad Med3DVLM & -- & \sd{86.5}{$+$12.3} & \sd{48.2}{$-$2.6} & -- & -- & -- & -- & -- & \sd{16.9}{$+$8.2} & -- \\
    \rowcolor{white}
    \quad RadFM & -- & \sd{82.9}{$+$7.5} & \sd{44.5}{$-$0.5} & -- & -- & -- & -- & -- & \sd{13.3}{$+$4.4} & -- \\
    \rowcolor{white}
    \quad M3D-LaMed & -- & \sd{80.7}{$+$7.0} & \sd{45.0}{$-$5.8} & -- & -- & -- & -- & -- & \sd{14.4}{$+$5.8} & -- \\
    \rowcolor{white}
    \quad CT-CHAT & -- & \sd{76.3}{$+$1.3} & \sd{47.6}{$-$1.6} & -- & -- & -- & -- & -- & \sd{9.7}{$+$3.6} & -- \\
    \midrule
    \rowcolor{cyan!10}
    \multicolumn{1}{l}{\textbf{F4 Other anatomical structures}} &  &  & \nq{737} &  &  &  &  &  & \nq{675} &  \\
    \rowcolor{cyan!10}
    \quad Med3DVLM & -- & -- & \sd{94.7}{$-$0.5} & -- & -- & -- & -- & -- & \sd{46.0}{$+$7.6} & -- \\
    \rowcolor{cyan!10}
    \quad RadFM & -- & -- & \sd{91.9}{$-$0.7} & -- & -- & -- & -- & -- & \sd{42.4}{$+$3.3} & -- \\
    \rowcolor{cyan!10}
    \quad M3D-LaMed & -- & -- & \sd{41.1}{$+$8.7} & -- & -- & -- & -- & -- & \sd{43.1}{$+$4.4} & -- \\
    \rowcolor{cyan!10}
    \quad CT-CHAT & -- & -- & \sd{93.6}{$-$1.4} & -- & -- & -- & -- & -- & \sd{41.0}{$+$7.7} & -- \\
    \midrule
    \rowcolor{white}
    \multicolumn{1}{l}{\textbf{F5 Restoration presence and type}} & \nq{2,050} &  & \nq{19} &  &  &  &  &  &  &  \\
    \rowcolor{white}
    \quad Med3DVLM & \sd{77.3}{$+$14.9} & -- & \sd{42.1}{$+$10.5} & -- & -- & -- & -- & -- & -- & -- \\
    \rowcolor{white}
    \quad RadFM & \sd{72.0}{$+$9.9} & -- & \sd{36.8}{$-$5.3} & -- & -- & -- & -- & -- & -- & -- \\
    \rowcolor{white}
    \quad M3D-LaMed & \sd{76.4}{$+$16.2} & -- & \sd{21.1}{$-$10.5} & -- & -- & -- & -- & -- & -- & -- \\
    \rowcolor{white}
    \quad CT-CHAT & \sd{70.3}{$+$19.1} & -- & \sd{31.6}{0.0} & -- & -- & -- & -- & -- & -- & -- \\
    \midrule
    \rowcolor{cyan!10}
    \multicolumn{1}{l}{\textbf{F6 Restoration localization}} & \nq{54} &  & \nq{53} &  &  & \nq{241} &  &  &  &  \\
    \rowcolor{cyan!10}
    \quad Med3DVLM & \sd{88.9}{$+$5.6} & -- & \sd{98.1}{$+$7.5} & -- & -- & \sd{64.0}{$+$17.9} & -- & -- & -- & -- \\
    \rowcolor{cyan!10}
    \quad RadFM & \sd{46.3}{$+$5.6} & -- & \sd{69.8}{$+$3.8} & -- & -- & \sd{58.5}{$+$7.1} & -- & -- & -- & -- \\
    \rowcolor{cyan!10}
    \quad M3D-LaMed & \sd{55.6}{$+$11.1} & -- & \sd{37.7}{$+$3.8} & -- & -- & \sd{57.9}{$+$8.7} & -- & -- & -- & -- \\
    \rowcolor{cyan!10}
    \quad CT-CHAT & \sd{88.9}{$+$46.3} & -- & \sd{81.1}{0.0} & -- & -- & \sd{55.9}{$+$8.4} & -- & -- & -- & -- \\
    \midrule
    \rowcolor{white}
    \multicolumn{1}{l}{\textbf{F7 Counting}} &  &  &  & \nq{137} &  &  &  &  &  &  \\
    \rowcolor{white}
    \quad Med3DVLM & -- & -- & -- & \sd{0.56}{$-$0.25} & -- & -- & -- & -- & -- & -- \\
    \rowcolor{white}
    \quad RadFM & -- & -- & -- & \sd{0.60}{$-$0.13} & -- & -- & -- & -- & -- & -- \\
    \rowcolor{white}
    \quad M3D-LaMed & -- & -- & -- & \sd{0.61}{$-$0.10} & -- & -- & -- & -- & -- & -- \\
    \rowcolor{white}
    \quad CT-CHAT & -- & -- & -- & \sd{0.64}{$-$0.10} & -- & -- & -- & -- & -- & -- \\
    \midrule
    \rowcolor{cyan!10}
    \multicolumn{1}{l}{\textbf{F8 Roles and multi-hop relations}} & \nq{50} &  & \nq{34} & \nq{2} &  & \nq{265} &  & \nq{54} &  &  \\
    \rowcolor{cyan!10}
    \quad Med3DVLM & \sd{50.0}{$-$6.0} & -- & \sd{58.8}{$-$2.9} & \sd{0.50}{0.00} & -- & \sd{67.9}{$+$14.4} & -- & \sd{54.9}{$+$14.8} & -- & -- \\
    \rowcolor{cyan!10}
    \quad RadFM & \sd{48.0}{$-$4.0} & -- & \sd{55.9}{$+$2.9} & \sd{0.50}{0.00} & -- & \sd{63.0}{$+$6.3} & -- & \sd{39.2}{$-$3.7} & -- & -- \\
    \rowcolor{cyan!10}
    \quad M3D-LaMed & \sd{54.0}{$+$4.0} & -- & \sd{47.1}{$-$5.9} & \sd{0.50}{0.00} & -- & \sd{68.6}{$+$13.9} & -- & \sd{46.6}{$+$6.5} & -- & -- \\
    \rowcolor{cyan!10}
    \quad CT-CHAT & \sd{56.0}{$+$14.0} & -- & \sd{58.8}{$+$11.8} & \sd{0.50}{0.00} & -- & \sd{60.3}{$+$24.3} & -- & \sd{39.2}{$-$9.0} & -- & -- \\
    \bottomrule
    \end{tabular}
    \endgroup
\end{table*}

\subsection{Generalization to Unseen Wordings}
\label{supp:results_wording}
Two of the nine wordings per template are reserved for testing, yielding 6,874 questions with unseen phrasings. Across all four models, \cref{tab:supp_heldout} shows no systematic degradation, with small changes in MAE, box IoU, and GREEN. Larger fluctuations in span-set and choice-set F1 should be interpreted cautiously, as these subsets contain only 18 and 13 held-out questions, respectively. These results suggest robustness to rephrasing within familiar templates, rather than dependence on their exact training wordings.

\begin{table*}[t]
    \centering
    \caption{Results of the fine-tuned models by question family, F9--F16 (\cref{tab:supp_families}); in parentheses, the difference with respect to the blind fine-tuning.  Each answer type is scored with its own metric, as in \cref{tab:main_answer_types}. Grey italic numbers give the test questions of each answer type.}
    \label{tab:supp_families_results_b}
    \begingroup
    \scriptsize
    \setlength{\tabcolsep}{3.5pt}
    \begin{tabular}{l@{\hspace{6pt}}cccccccccc}
    \toprule
    & \multicolumn{3}{c}{\textbf{Accuracy (\%) $\uparrow$}} & \multicolumn{2}{c}{\textbf{MAE $\downarrow$}} &
    \multicolumn{3}{c}{\textbf{F1 (\%) $\uparrow$}} & \textbf{3D IoU $\uparrow$} & \textbf{GREEN $\uparrow$} \\
    \cmidrule(lr){2-4}\cmidrule(lr){5-6}\cmidrule(lr){7-9}\cmidrule(lr){10-10}\cmidrule(l){11-11}
    & \textbf{Yes/No} & \textbf{FDI} & \textbf{Choice} & \textbf{Count} & \textbf{Distance} & \textbf{FDI set} & \textbf{Span set} & \textbf{Choice set} & \textbf{Box} & \textbf{Free text} \\
    \midrule
    \rowcolor{white}
    \multicolumn{1}{l}{\textbf{F9 Arch-level reasoning}} & \nq{1,170} &  &  &  &  &  & \nq{74} &  &  &  \\
    \rowcolor{white}
    \quad Med3DVLM & \sd{83.2}{$+$10.0} & -- & -- & -- & -- & -- & \sd{60.7}{$+$19.4} & -- & -- & -- \\
    \rowcolor{white}
    \quad RadFM & \sd{81.4}{$+$9.7} & -- & -- & -- & -- & -- & \sd{47.0}{$+$3.7} & -- & -- & -- \\
    \rowcolor{white}
    \quad M3D-LaMed & \sd{82.8}{$+$10.2} & -- & -- & -- & -- & -- & \sd{56.1}{$+$11.4} & -- & -- & -- \\
    \rowcolor{white}
    \quad CT-CHAT & \sd{76.7}{$+$26.2} & -- & -- & -- & -- & -- & \sd{48.8}{$+$27.5} & -- & -- & -- \\
    \midrule
    \rowcolor{cyan!10}
    \multicolumn{1}{l}{\textbf{F10 Geometry and measurement}} & \nq{284} &  & \nq{170} &  &  &  &  &  &  &  \\
    \rowcolor{cyan!10}
    \quad Med3DVLM & \sd{79.9}{$+$12.7} & -- & \sd{47.6}{$-$4.7} & -- & -- & -- & -- & -- & -- & -- \\
    \rowcolor{cyan!10}
    \quad RadFM & \sd{57.4}{$+$1.1} & -- & \sd{48.2}{$-$4.1} & -- & -- & -- & -- & -- & -- & -- \\
    \rowcolor{cyan!10}
    \quad M3D-LaMed & \sd{67.3}{$+$3.5} & -- & \sd{54.7}{$-$1.8} & -- & -- & -- & -- & -- & -- & -- \\
    \rowcolor{cyan!10}
    \quad CT-CHAT & \sd{78.9}{$+$10.9} & -- & \sd{48.2}{$-$6.5} & -- & -- & -- & -- & -- & -- & -- \\
    \midrule
    \rowcolor{white}
    \multicolumn{1}{l}{\textbf{F11 Grounding}} &  & \nq{2,085} & \nq{24} &  &  &  &  &  & \nq{2,220} &  \\
    \rowcolor{white}
    \quad Med3DVLM & -- & \sd{86.6}{$+$13.1} & \sd{50.0}{$-$12.5} & -- & -- & -- & -- & -- & \sd{41.3}{$+$13.8} & -- \\
    \rowcolor{white}
    \quad RadFM & -- & \sd{81.6}{$+$6.8} & \sd{50.0}{$+$8.3} & -- & -- & -- & -- & -- & \sd{35.1}{$+$7.0} & -- \\
    \rowcolor{white}
    \quad M3D-LaMed & -- & \sd{81.3}{$+$7.3} & \sd{50.0}{$+$4.2} & -- & -- & -- & -- & -- & \sd{37.4}{$+$9.4} & -- \\
    \rowcolor{white}
    \quad CT-CHAT & -- & \sd{75.4}{$+$0.8} & \sd{54.2}{$-$4.2} & -- & -- & -- & -- & -- & \sd{29.7}{$+$9.2} & -- \\
    \midrule
    \rowcolor{cyan!10}
    \multicolumn{1}{l}{\textbf{F12 Free-text descriptions}} &  &  &  &  &  &  &  &  &  & \nq{1,980} \\
    \rowcolor{cyan!10}
    \quad Med3DVLM & -- & -- & -- & -- & -- & -- & -- & -- & -- & \sd{39.6}{$+$4.4} \\
    \rowcolor{cyan!10}
    \quad RadFM & -- & -- & -- & -- & -- & -- & -- & -- & -- & \sd{37.7}{$+$2.9} \\
    \rowcolor{cyan!10}
    \quad M3D-LaMed & -- & -- & -- & -- & -- & -- & -- & -- & -- & \sd{38.9}{$+$3.7} \\
    \rowcolor{cyan!10}
    \quad CT-CHAT & -- & -- & -- & -- & -- & -- & -- & -- & -- & \sd{36.7}{$+$1.0} \\
    \midrule
    \rowcolor{white}
    \multicolumn{1}{l}{\textbf{F13 Treatments and pathologies}} & \nq{1,858} &  & \nq{71} &  &  &  &  &  &  &  \\
    \rowcolor{white}
    \quad Med3DVLM & \sd{68.9}{$+$9.0} & -- & \sd{78.9}{$+$7.0} & -- & -- & -- & -- & -- & -- & -- \\
    \rowcolor{white}
    \quad RadFM & \sd{66.4}{$+$6.9} & -- & \sd{66.2}{$-$1.4} & -- & -- & -- & -- & -- & -- & -- \\
    \rowcolor{white}
    \quad M3D-LaMed & \sd{67.6}{$+$7.9} & -- & \sd{70.4}{$-$2.8} & -- & -- & -- & -- & -- & -- & -- \\
    \rowcolor{white}
    \quad CT-CHAT & \sd{64.9}{$+$6.5} & -- & \sd{78.9}{$+$8.5} & -- & -- & -- & -- & -- & -- & -- \\
    \midrule
    \rowcolor{cyan!10}
    \multicolumn{1}{l}{\textbf{F14 Mandibular canal}} & \nq{163} &  & \nq{124} &  & \nq{532} &  &  &  &  &  \\
    \rowcolor{cyan!10}
    \quad Med3DVLM & \sd{87.1}{$+$2.5} & -- & \sd{61.3}{$+$11.3} & -- & \sd{1.57}{$-$0.08} & -- & -- & -- & -- & -- \\
    \rowcolor{cyan!10}
    \quad RadFM & \sd{84.0}{$-$1.8} & -- & \sd{56.5}{$+$3.2} & -- & \sd{1.55}{$-$0.08} & -- & -- & -- & -- & -- \\
    \rowcolor{cyan!10}
    \quad M3D-LaMed & \sd{84.0}{0.0} & -- & \sd{53.2}{$+$1.6} & -- & \sd{1.52}{$-$0.11} & -- & -- & -- & -- & -- \\
    \rowcolor{cyan!10}
    \quad CT-CHAT & \sd{87.1}{$+$1.2} & -- & \sd{47.6}{$+$3.2} & -- & \sd{1.55}{$-$0.12} & -- & -- & -- & -- & -- \\
    \midrule
    \rowcolor{white}
    \multicolumn{1}{l}{\textbf{F15 Impacted, developing teeth}} & \nq{68} &  & \nq{152} &  &  &  &  &  &  &  \\
    \rowcolor{white}
    \quad Med3DVLM & \sd{52.9}{$+$10.3} & -- & \sd{41.4}{$+$3.3} & -- & -- & -- & -- & -- & -- & -- \\
    \rowcolor{white}
    \quad RadFM & \sd{36.8}{$+$16.2} & -- & \sd{40.8}{$-$1.3} & -- & -- & -- & -- & -- & -- & -- \\
    \rowcolor{white}
    \quad M3D-LaMed & \sd{45.6}{$+$14.7} & -- & \sd{39.5}{$+$3.3} & -- & -- & -- & -- & -- & -- & -- \\
    \rowcolor{white}
    \quad CT-CHAT & \sd{61.8}{$+$22.1} & -- & \sd{48.0}{$+$3.3} & -- & -- & -- & -- & -- & -- & -- \\
    \midrule
    \rowcolor{cyan!10}
    \multicolumn{1}{l}{\textbf{F16 Jawbone atrophy and lesions}} &  &  & \nq{86} &  &  & \nq{36} &  &  &  &  \\
    \rowcolor{cyan!10}
    \quad Med3DVLM & -- & -- & \sd{26.7}{$-$8.1} & -- & -- & \sd{27.1}{$-$2.5} & -- & -- & -- & -- \\
    \rowcolor{cyan!10}
    \quad RadFM & -- & -- & \sd{33.7}{$+$3.5} & -- & -- & \sd{36.1}{$+$0.2} & -- & -- & -- & -- \\
    \rowcolor{cyan!10}
    \quad M3D-LaMed & -- & -- & \sd{39.5}{$+$7.0} & -- & -- & \sd{38.7}{$+$6.0} & -- & -- & -- & -- \\
    \rowcolor{cyan!10}
    \quad CT-CHAT & -- & -- & \sd{41.9}{$+$11.6} & -- & -- & \sd{25.6}{$+$0.7} & -- & -- & -- & -- \\
    \bottomrule
    \end{tabular}
    \endgroup
\end{table*}

\subsection{Results by Question Tier}
\cref{tab:supp_tiers_results} shows that all models outperform their blind controls on recognition (T1) yes/no questions and localization (T2) tooth identification and bounding-box prediction, suggesting that visual input helps identify and locate patient-specific structures. Counting also improves in relational/compositional tasks (T4), consistent with a benefit for aggregating information across structures. In contrast, measurement (T3) shows only small improvements in distance estimation, while choice accuracy falls below the blind controls, suggesting that recognizing structures does not necessarily translate into precise geometric assessment. Clinical assessment (T5) benefits more on yes/no than choice questions, possibly reflecting greater difficulty in distinguishing detailed clinical categories than in making binary judgments. Free-text synthesis (T6) improves only modestly, suggesting that integrating visual findings into patient-specific descriptions remains challenging.

\subsection{Results by Question Family}
\label{supp:results_family}
\cref{tab:supp_families_results_a,tab:supp_families_results_b} show gains over blind controls across all models in tooth presence (F1), restoration presence (F5), arch-level reasoning (F9), and tooth identification and box prediction (F11), suggesting that visual input helps recover patient-specific structures and their arrangement. However, geometry choice questions (F10) perform worse than the blind controls, while canal distance estimates (F14) improve only marginally, suggesting that these benefits do not consistently extend to precise spatial comparisons and measurements. Pulp localization (F3) remains difficult despite improved identification of the associated tooth, suggesting a gap between recognizing anatomical context and precisely locating a structure. Low scores for jawbone atrophy and lesions (F16) may reflect difficulties with the more detailed clinical characterization these questions require. M3D-LaMed's lower choice accuracy in tooth type (F2) and other anatomical structures (F4) is also evident in its blind control, so this gap cannot be attributed solely to visual processing. Small question groups should be interpreted cautiously, as individual errors can substantially affect their scores.


{
\small
\IfFileExists{suppbib.bbl}{
}{}
}


\end{document}